\documentclass[11pt,a4paper]{article}

\usepackage[utf8]{inputenc}
\usepackage[T1]{fontenc}
\usepackage{lmodern}
\usepackage[english]{babel}
\usepackage[margin=2.5cm]{geometry}
\usepackage{microtype}
\usepackage{graphicx}
\usepackage{amsmath,amssymb}
\usepackage{dsfont}
\usepackage{multirow}
\usepackage{booktabs}
\usepackage{subfig}
\usepackage[font=small]{caption}
\usepackage{authblk}
\usepackage[numbers,sort&compress]{natbib}
\usepackage[colorlinks,allcolors=blue]{hyperref}
\usepackage{orcidlink}

\title{Bootstrap-driven graph learning\\ for multivariate self-similarity analysis}

\author[1]{Charles-G\'erard Lucas\thanks{Corresponding author: \href{mailto:charles-gerard.lucas@inria.fr}{charles-gerard.lucas@inria.fr}}\,\orcidlink{0000-0002-1517-9862}}
\author[2]{Patrice Abry\,\orcidlink{0000-0002-7096-8290}}
\author[3]{Herwig Wendt\,\orcidlink{0000-0001-6930-3083}}
\author[4]{Gustavo Didier\,\orcidlink{0000-0003-1363-5868}}
\affil[1]{Univ. Grenoble Alpes, Inria, CNRS, Grenoble INP, LJK, Grenoble, France}
\affil[2]{CNRS, Ecole Normale Sup\'erieure de Lyon, Laboratoire de Physique, Lyon, France}
\affil[3]{Univ Toulouse, Toulouse INP, CNRS, IRIT, Toulouse, France}
\affil[4]{Math. Dept., Tulane University, New Orleans, USA}
\date{}

\begin{document}

\maketitle

\begin{abstract}
In many contemporary applications, large numbers of sensors produce collections of scale-free time series that together encode the dynamical properties of a shared latent system.
Multivariate self-similarity analysis offers a coherent framework for studying such systems by producing a set of self-similarity parameter estimates whose number matches that of the observed time series. This work aims to quantify the multivariate structure carried by the collection of self-similarity parameters. Rather than interpreting these estimates individually, we aim to characterise how they relate to one another within the multivariate system.
To this end, we learn a weighted graph driven by the behaviour of the estimator, encoding similarities between the resulting self-similarity parameters. The weights are derived from pairwise equality-test p-values obtained through a multivariate time-scale block-bootstrap procedure combined with an eigen-wavelet estimator.
The resulting graph captures the multivariate organisation of scaling behaviour. Numerical experiments demonstrate its advantages over conventional similarity measures for cluster recovery and its potential to improve parameter estimation through graph-based pooling. An application to multichannel EEG further illustrates the complementary discriminative information carried by the learned graph.
\end{abstract}


\section{Introduction}

\noindent{\bf Context.\quad}
Many time series exhibit only a limited range of characteristic scales, whereas scale-free time series display relationships across a broad continuum of scales governed by scaling exponents. Scale-free dynamics arise in diverse domains, including Internet traffic, finance, geography, infraslow brain activity and turbulence~\cite{doukhan2002theory}. In this
context, estimating scaling exponents is a central task.
Self-similarity, a canonical model for scale-free behaviour, has been extensively developed in the univariate setting and more recently extended to multivariate data describing a common system \cite{abry:didier:2018:n-variate}.
Multivariate self-similarity provides a joint description of
scale-free temporal dynamics by producing a collection of scaling exponent estimates whose cardinality matches the number of observed components. For large numbers of components, the resulting collection constitutes a high-dimensional parameter object whose internal structure is itself informative about the underlying system. However, when several components share identical scaling exponents, their finite-sample estimates may differ, making it necessary to quantify how these estimates relate to one another.
More generally, this raises the question of how to represent and learn the structure carried by collections of scaling exponents. In high-dimensional multivariate settings, graph representations provide a natural framework for describing the organisation of scaling parameters. In the context of scale-free dynamics, however, such graph structures are not directly observable, as they are defined by the unknown equalities between the $H_m$, and must instead be inferred from pairwise statistical comparisons.
A graph representation is particularly attractive because it transforms these local statistical comparisons into a global representation of the multivariate organisation of the parameter vector.

\noindent{\bf Related works.\quad}
Multivariate self-similarity is commonly modelled through the
operator fractional Brownian motion (ofBm), a multivariate
Gaussian self-similar process with stationary increments
\cite{maejima:mason:1994,mason:xiao:2002,didier:pipiras:2011,amblard:coeurjolly:2011,Coeurjolly2013ESAIMwamfbm}. Its scale-free
behaviour is governed by a vector of self-similarity parameters $\underline{H}$, whose estimation is central to multivariate analysis \cite{abry:didier:2018:n-variate}. Wavelet-based methods have enabled the development of robust estimators of $\underline{H}$ \cite{abry:didier:2018:n-variate,lucas2024multivariate}, yielding an asymptotically multivariate Gaussian distribution.

This asymptotic behaviour naturally motivates pairwise equality tests for the  parameters $H_m$. Building on this property, previous works \cite{WendtSSP18} introduced a wavelet-domain block-bootstrap procedure to approximate the estimation covariance and to test the global
hypothesis $H_1=\cdots=H_M$ from a single finite-size $M$-variate observation.
When this hypothesis is rejected for $M>2$, the problem becomes that of identifying groups of equal parameters within $\underline{H}$.
This question was addressed in \cite{lucas2022icassp} through a bootstrap procedure testing the $M-1$ consecutive inequalities
$H_m \leq H_{m+1}$, $m=1,\ldots,M-1$. However, this approach relies on an approximate distribution of the test statistics for $M>2$, which results in  poor control of the confidence level and limited test power, even for moderate dimensions (e.g., $M=6$).

A stronger strategy, based on testing all $M(M-1)/2$ pairwise equalities between the parameters $H_m$, was proposed in \cite{lucas2026counting} through a graph-based construction. A graph approach without parametric modelling was also introduced in \cite{orejola2024identifying}, but its scope remains limited.
While the method of \cite{lucas2026counting} achieves promising clustering performance, several questions remain open regarding its behavior with increasing sample size and dimension, its sensitivity to the mixing structure, and its performance relative to conventional alternatives. The present work
develops the approach to its full potential by devising several different  similarity measures, by exploring the benefits of a page-rank based graph regularization strategy,
and by investigating how the learned structure can be exploited beyond clustering, both for parameter estimation and for scaling exponent discrimination.
These developments contribute to the broader aspect of graph learning~\cite{dong2019learning,kalofolias2016how} from multiscale statistical inference, where similarities are derived not directly from observations but from inferred scaling parameters and their pairwise statistical relationship.

\noindent{\bf Goals, contributions and outline.\quad}
The present work aims to learn a similarity graph capturing the multivariate organisation of the self-similarity parameter vector $\underline{H}$ from a single finite-size multivariate observation. The key methodological
contribution
is to construct graph similarities
that account not only for differences between parameter estimates but also for their pairwise estimation uncertainty.

Section~\ref{sec:selfsimilarity} recalls the multivariate fractional Brownian motion (mfBm), a versatile version of ofBm well-suited to real-world applications \cite{lucas2024multivariate}, and the eigen-wavelet estimator of $\underline{H}$. Building on this estimator, Section~\ref{sec:clustering} develops a graph learning procedure relying on bootstrap-based pairwise statistical tests in the wavelet domain, combining isolated-node detection, statistical similarity measures and graph regularization. Section~\ref{sec:performance} assesses the accuracy of the bootstrap procedure, compares alternative classical graph constructions, and investigates the influence of sample size, dimension and separation between scaling exponents through extensive Monte Carlo experiments. It further demonstrates the potential of graph-based pooling to improve parameter estimation. Finally, Section~\ref{sec:epilepsy} illustrates the complementary discriminative information carried by the statistical similarity structure through an application to multichannel electroencephalogram recordings, in a context of epilepsy seizure (preictal state) early-detection.

All estimation and clustering procedures are implemented by the authors and made publicly available at \url{https://github.com/charlesglucas/ofbm_tools}.

\section{Multivariate self-similarity}
\label{sec:selfsimilarity}

\subsection{Model}

\emph{Operator fractional Brownian motion} (ofBm) provides a versatile multivariate generalization of fractional Brownian motion (fBm), the unique self-similar centered Gaussian process with stationary increments \cite{didier:pipiras:2011,pipiras2017long}. In this work, we focus on the multivariate fBm (mfBm), a particular instance of
ofBm obtained by mixing $M$ univariate fBm components
$X_m(t)$, $m=1,\ldots,M$, each with its own Hurst exponent
$\underline{H}=(H_1,\ldots,H_M)$ and point correlation matrix $\mathbf{\Sigma}$,
through an $M\times M$ positive-definite mixing matrix $\mathbf{W}$ \cite{lucas2024multivariate}:
\begin{equation}\label{e:Y=WX}
Y_{\mathbf{W},\underline{H},\mathbf{\Sigma}}(t)
= \mathbf{W} X(t),
\quad
X(t)=(X_1(t),\ldots,X_M(t))^\top.
\end{equation}
The resulting process satisfies an operator self-similarity property,
\begin{equation}
\label{equ:ssmulti}
\{Y(t)\}_{t\in\mathbb{R}}
\stackrel{\mathrm{f.d.d.}}{=}
\{a^{\mathbf{H}}\,Y(t/a)\}_{t\in\mathbb{R}},
\qquad a>0,
\end{equation}
where the matrix Hurst exponent is
\begin{equation}
\mathbf{H} = \mathbf{W}\,\mathrm{diag}(\underline{H})\,\mathbf{W}^{-1},
\qquad
a^{\mathbf{H}} = \sum_{k\ge 0} \frac{\log^k(a)}{k!}\,\mathbf{H}^k.
\end{equation}

\subsection{Self-similarity parameter estimation}

The parameter vector $\underline{H}=(H_1,\ldots,H_M)$ is a key
quantity in applications as it governs the temporal behavior of $Y_{\mathbf{W},\underline{H},\mathbf{\Sigma}}(t)$. Its estimation typically relies on the multivariate
discrete wavelet transform (DWT) of the process, defined through the vectors
$D_Y(2^j,k) = (D_{Y_1}(2^j,k),\ldots, $ $D_{Y_M}(2^j,k)), k\in\mathbb{Z},\ j\in\{j_1,\ldots,j_2\}$,
where the entries are
$D_{Y_m}(2^j,k)
= \int_{\mathbb{R}} 2^{-j/2}\,\psi_0(2^{-j}t-k)\,Y_m(t)\,dt$,
with $\psi_0$ a mother wavelet \cite{Mallat1998}.

From these coefficients, the wavelet spectrum
\begin{equation}
\label{equ:Sjq}
\mathbf{S}(2^j)
= \frac{1}{n_j}\sum_{k=1}^{n_j} D_Y(2^j,k)D_Y(2^j,k)^{\top},
\; n_j=\mathrm{card}(D_Y(2^j,\cdot)),
\end{equation}
has eigenvalues $\lambda_m(2^j)$ that follow the asymptotic scaling law
$\lambda_m(2^j)\sim 2^{j(2H_m+1)}$ as $j\to\infty$
\cite{abry:didier:2018:n-variate}.
This motivates the construction of the estimator
\begin{equation}
\label{eq:Hestim}
\hat H_m
= \frac{1}{2}\sum_{j=j_1}^{j_2} v_j \log_2\lambda_m(2^j) - \frac{1}{2},
\qquad m=1,\ldots,M,
\end{equation}
with regression weights $v_j$ as in \cite{WendtSSP18}.

To mitigate eigenvalue-repulsion bias, a correction of this estimator has been proposed in \cite{lucas2024multivariate}: the method reproduces the bias of $\log_2\lambda_m(2^j)$ across scale $2^j$ to debias the linear regression.
The resulting estimator $\underline{\hat H}=(\hat H_1,\ldots,\hat H_M)$ is asymptotically unbiased and jointly Gaussian in the joint limit of large sample size and large scales
\cite{abry:didier:2018:n-variate}.

\section{Self-similarity parameter graph}
\label{sec:clustering}

In this section, we learn a graph to quantify the relations between self-similarity parameters from a single finite-size observation of an mfBm. The method relies on the asymptotic normality of $(\hat H_1,\ldots,\hat H_M)$. The graph learning relies on two steps.
First, we design a statistical test to detect parameters $H_m$ distinct from
all
other parameters, in order to identify them as isolated in the graph.
Second, we design several variants of graph similarity matrices, including an exploration of the benefits of incorporating a Page Rank based formulation.
In both steps, a bootstrap estimator is used to approximate the unknown quantities involved \cite{efron1994introduction,davison1997bootstrap,hall2013bootstrap}.

\subsection{Pairwise dissimilarity statistical measure}

To measure how close two self-similarity parameters $H_m$ and $H_{m'}$,
$1 \le m,m' \le M$, are, it is natural to use the estimates in \eqref{eq:Hestim} and to consider the statistic
\begin{equation}
\hat\delta_{m,m'} = \hat H_{m'} - \hat H_{m},
\end{equation}
which is asymptotically Gaussian under mild assumptions \cite{abry:didier:2018:n-variate},
\begin{equation}
\label{eq:testStatistic}
\hat\delta_{m,m'} \sim
\mathcal{N}\!\left(H_{m'} - H_{m},\, \sigma_{m,m'}^{2}\right).
\end{equation}
This allows us to construct a test for the equality of a pair of parameters, that is, for the hypothesis
\begin{equation}
\label{hypo:pair}
\mathcal{H}^{(m,m')}_0 : H_m = H_{m'}, \qquad m' \neq m.
\end{equation}
The corresponding $p$-value is given by
\begin{equation}
\label{equ-pvalue}
p_{m,m'}
= 2\Bigl(1 - F_{\mathcal{N}(0,\sigma_{m,m'}^{2})}
\bigl(|\hat\delta_{m,m'}|\bigr)\Bigr),
\end{equation}
which corresponds to the probability of observing the value
$\hat\delta_{m,m'}$ under the null hypothesis $\mathcal{H}^{(m,m')}_0$.
Here, $F_{\mathcal{N}(0,\sigma_{m,m'}^{2})}$ denotes the cumulative
distribution function of a centered Gaussian distribution with variance
$\sigma_{m,m'}^{2}$.

We denote by $d_\alpha^{(m,m')}$ the decision of the test of $\mathcal{H}^{(m,m')}_0$ at significance level $\alpha$,
\begin{equation}
\label{equ:pairwise}
d_\alpha^{(m,m')} =
\begin{cases}
1, & \mathcal{H}^{(m,m')}_0 \text{ rejected},\\[0.2em]
0, & \text{otherwise},
\end{cases}
\end{equation}
where the rejection criterion, based on $p_{m,m'}$, is specified in Section~\ref{sec:single_detect}.

\subsection{Bootstrap estimation for statistical measures}

Since only one realization of the mfBm is observed, the quantities of interest $\sigma_{m,m'}$ and $p_{m,m'}$ are not directly accessible and must be inferred from the single available realization of the statistic $\hat{\delta}_{m,m'}$.
To this end, we adopt a block-bootstrap estimation strategy \cite{lahiri03,Zoubir2004} applied to the multivariate DWT coefficients $D(2^j,k)$, $k=1,\ldots,n_j$, which preserves their dependence structure across both time and scale \cite{WendtSSP18}. At each scale $2^j$, we generate $R$ bootstrap replications
\begin{equation}
D_j^{*(r)}=
\left(D^{*(r)}(2^j,1),\ldots,D^{*(r)}(2^j,n_j)\right),
\end{equation}
for $r=1,\ldots,R$, by sampling with replacement $\left\lceil n_j/L_B \right\rceil$ blocks from the collection
\[
\left\{\left(D(2^j,k),\ldots,D(2^j,k+L_B-1)\right)\right\}_{k=1,\ldots,n_j}
\]
of overlapping circularized blocks of length $L_B$.

For each bootstrap sample, we recompute successively $\mathbf{S}^{*(r)}(2^j)$, $\lambda_m^{*(r)}(2^j)$, and $\hat{H}_m^{*(r)}$ using Eqs.~(\ref{equ:Sjq}-\ref{eq:Hestim}). This allows us to define bootstrap versions of the test statistics, for $r=1,\ldots,R$, under $\mathcal{H}_0^{(m,m')}$ as
\begin{equation}
\hat{\delta}^{*(r)}_{m,m'}
=
\left(\hat{H}^{*(r)}_{m'} - \hat{H}^{*(r)}_{m}\right)
-
\left(\hat{H}_{m'} - \hat{H}_{m}\right).
\end{equation}
The empirical distribution of $\hat{\delta}^{*(r)}_{m,m'}$ provides an approximation of the distribution of $\hat{\delta}_{m,m'}$ under $\mathcal{H}_0^{(m,m')}$. From this distribution, we can estimate the variance $(\hat \sigma^*_{m,m'})^2$, and then compute the corresponding p-value $\hat p^*_{m,m'}$ using Eq.~\eqref{equ-pvalue}.
Importantly, denoting by $\hat{\Gamma}^*$ the bootstrap covariance matrix of the multivariate estimates of $\underline{H}$, we have $(\hat{\sigma}^*_{m,m'})^2 = \hat{\Gamma}^*_{m,m} + \hat{\Gamma}^*_{m',m'} - 2\hat{\Gamma}^*_{m,m'}$. The pairwise statistical measures thus account for both the marginal estimation uncertainties and the statistical dependence between the self-similarity parameter estimates, which are thus incorporated into the graph construction.

\subsection{Detecting isolated self-similarity parameters}
\label{sec:single_detect}

A self-similarity parameter $H_m$ is said to be isolated if $H_m \neq H_{m'}$ for all $m' \neq m$.
To assess this property, we test the composite null hypothesis
\begin{equation}
\label{eq:global-null}
\mathcal{H}^{(m)}_0 : \; \exists\, m' \neq m \text{ such that } H_m = H_{m'}.
\end{equation}
This null hypothesis $\mathcal{H}^{(m)}_0$ is rejected whenever all  constituent pairwise equality hypotheses \eqref{hypo:pair} are rejected.
Following \cite{lucas2026counting}, the decision rule for $\mathcal{H}^{(m)}_0$ at a significance level $\alpha$ reads
\begin{equation}
\label{eq:finaltest}
d_\alpha^{(m)}
= \prod_{m' \neq m} d_\alpha^{(m,m')}
=
\begin{cases}
1, & \mathcal{H}^{(m)}_0 \text{ rejected},\\[0.2em]
0, & \text{otherwise}.
\end{cases}
\end{equation}
This intersection-union testing strategy controls the probability of falsely declaring a parameter isolated at level $\alpha$.

We formulate the individual decisions $d_{\alpha}^{(m,m')}$ using the Benjamini--Hochberg procedure \cite{benjamini1995FDR}.
Let $\pi$ be the permutation that orders the p-values increasingly,
$\hat p^*_{m,\pi(1)} < \cdots < \hat p^*_{m,\pi(M-1)}$.
The Benjamini-Hochberg decisions are then
\begin{equation}
\label{eq:BHcorrection}
d_{\alpha}^{(m,m')}
=
\begin{cases}
1, &
\displaystyle
\pi^{-1}(m') \le
\underset{j \in \{1,\ldots,M-1\}}{\mathrm{\arg \, \max}}
\left\{
j \, \mathds{1}_{\hat p^*_{m,\pi(j)} < \frac{\alpha}{M-1} j}
\right\},
\\[0.8em]
0, & \text{otherwise}.
\end{cases}
\end{equation}

\subsection{Graph learning}
\noindent{\bf Similarity graph learning.\quad}
We now describe how the similarity graph is learned from the pairwise statistical measures.
The key feature of the proposed methodology is the way similarity information is encoded through a graph representation. In this graph, each vertex corresponds to one of the self-similarity parameters $H_m$, while the edge weights are constructed from the behavior of the test statistic $\hat \delta_{m,m'}$ (cf. Eq.~\eqref{eq:testStatistic}). This construction allows the graph to capture both statistical compatibility with equality between parameters and evidence of their separation.

Formally, we introduce the weighted graph
$\mathcal{G}(\mathcal{V},\mathcal{E},\mathcal{S})$,
where the vertex set $\mathcal{V}=\{1,\ldots,M\}$ is associated with the self-similarity parameters $(H_1,\ldots,H_M)$. The edge set $\mathcal{E}$ contains all pairs of vertices, and the matrix $\mathcal{S}\in\mathbb{R}^{M\times M}$ encodes the similarity weights. For any $m,m'\in\{1,\ldots,M\}$, the entries of $\mathcal{S}$ are defined as
\begin{equation}
\label{eq:similarity_matrix}
\mathcal{S}_{m,m'}=
\begin{cases}
\mathcal{W}_{m,m'}\,\mathcal{I}^{(\alpha)}_{m,m'}, & m\neq m',\\
0, & m=m',
\end{cases}
\end{equation}
where $\mathcal{I}^{(\alpha)}$ is the indicator matrix with entries
\begin{equation}
\mathcal{I}^{(\alpha)}_{m,m'}
=
(1-d_{\alpha}^{(m)})(1-d_{\alpha}^{(m')}).
\end{equation}
The role of $\mathcal{I}^{(\alpha)}$ is to disconnect vertices corresponding to parameters that have previously been identified as isolated through the testing procedure. Consequently, a parameter $H_m$ declared distinct from all others forms an isolated node in the graph.
The similarity term $\mathcal{W}_{m,m'}$ can be defined either from the bootstrap p-value, as in \cite{lucas2026counting},
\begin{equation}
\mathcal{W}^{\rm pval}_{m,m'} = p^{*}_{m,m'},
\end{equation}
or from the bootstrap standardized distance
\begin{equation}
\mathcal{W}^{\rm exp}_{m,m'}
=
\exp\!\left(
-\frac{|\hat{\delta}_{m,m'}|^2}
{2(\hat \sigma^{*}_{m,m'})^2}
\right).
\end{equation}
The corresponding weight matrices are denoted by $\mathcal{S}^{\rm pval}$ and $\mathcal{S}^{\rm exp}$, respectively. Although both similarity measures are monotonic functions of the same standardized statistic and therefore induce the same ordering of pairwise similarities, they are related through a nonlinear transformation. Consequently, they generate different affinity matrices and may lead to different clustering performances in practice.

\noindent{\bf Spectral clustering.\quad}
We briefly summarize the spectral clustering procedure~\cite{vonluxburg2007tutorial} used in this work. The strategy relies on the random-walk normalized graph Laplacian $\mathcal{L}_{\mathrm{rw}}$, whose entries are defined by
\begin{equation}
\label{eq:laplacian}
(\mathcal{L}_{\mathrm{rw}})_{m,m'}=
\begin{cases}
1, & \text{if } m=m' \text{ and } \mathbf{D}_{m,m}\neq 0,\\
-\dfrac{\mathcal{S}_{m,m'}}{\mathbf{D}_{m,m}}, & \text{if } m\neq m' \text{ and } \mathbf{D}_{m,m}\neq 0,\\
0, & \text{otherwise},
\end{cases}
\end{equation}
for all $m,m'\in\{1,\ldots,M\}$, where $\mathbf{D}$ denotes the diagonal degree matrix, defined by
\begin{equation}
\mathbf{D}_{m,m}=\sum_{k=1}^{M}\mathcal{S}_{m,k}, \qquad m=1,\ldots,M.
\end{equation}
Let $\varphi_1 \leq \cdots \leq \varphi_M$ be the eigenvalues of $\mathcal{L}_{\mathrm{rw}}$, with corresponding eigenvectors $v_1,\ldots,v_M$. It is well known that if the graph $\mathcal{G}$ contains $N_{\rm C}$ connected components, then the Laplacian $\mathcal{L}_{\mathrm{rw}}$ has exactly $N_{\rm C}$ zero eigenvalues, i.e., $\varphi_1=\cdots=\varphi_{N_{\rm C}}=0$.
If all vertices are detected as isolated, we set $\widehat N_C=M$. Otherwise, the number of clusters is estimated using the maximum eigengap criterion,
\begin{equation}
\label{eq:estNbClusterGraph}
\widehat{N}_{\rm C}
= \underset{k \in \{1,\ldots,M-1\}}{\operatorname{arg\,max}}
\left(\varphi_{k+1}-\varphi_k\right).
\end{equation}
The vertex set $\mathcal{V}=\{1,\ldots,M\}$ is then partitioned into $\hat{N}_{\rm C}$ clusters by applying $k$-means to the rows of the matrix $(v_1,\ldots,v_{\hat{N}_{\rm C}})$, formed by the eigenvectors associated with the $\hat{N}_{\rm C}$ smallest eigenvalues of $\mathcal{L}_{\mathrm{rw}}$.

\noindent{\bf PageRank-vector based formulation.\quad}
While the similarities defined above capture direct proximities between nodes in an underlying feature space, they do not explicitly account for the global connectivity structure of the graph. To incorporate this information, following \cite{bautista2019gamma}, we propose
an additional similarity measure based on the PageRank vector, which characterizes the relative importance of each node through a random-walk diffusion process and allows nodes with similar levels of structural importance to have comparable similarities, even if distant in the original feature space.
The PageRank vector $\hat{\mathbf{f}}$ associated with vector $\mathbf{y}$ and related to graph $\mathcal{G}(\mathcal{V},\mathcal{E},\mathcal{S})$ is defined as the solution of the following minimization problem~\cite{sokol2012generalized}:
\begin{equation}
	\hat{\mathbf{f}} = \underset{\mathbf f\in\mathbb R^M}{\operatorname{argmin}} \left\{ \mathbf f^\top \mathcal{L}_{\mathrm{rw}} \mathbf D^{-1} \mathbf f  + \eta (\mathbf f-\mathbf y)^\top \mathbf D^{-1} (\mathbf f-\mathbf y)  \right\},
\end{equation}
 with
 $\eta>0$ a real-valued parameter and reads:
\begin{equation}
\hat{\mathbf{f}} = \eta (\mathcal{L}_{\mathrm{rw}}^\top + \eta \mathbb{I})^{-1} \mathbf{y}.
\end{equation}
To each node $m$, one can associate a PageRank vector by picking $\mathbf{y} = \mathbf{e}^{(m)}$:
\begin{equation}
\hat{\mathbf{f}}^{(m)} = \eta (\mathcal{L}_{\mathrm{rw}}^\top + \eta \mathbb{I})^{-1} \mathbf{e}^{(m)}, \quad \forall m=1,\ldots,M,
\end{equation}
with $\mathbf{e}^{(m)}_k = 1$ if $m=k$ and  $\mathbf{e}^{(m)}_k = 0$ otherwise, for $k=1,\ldots,M$.
The coordinates of $\hat{\mathbf{f}}^{(m)}$ quantify the closeness of all other nodes to node $m$.
Finally, the PageRank similarity matrix is defined as:
\begin{equation}
\label{eq:PRmatrix}
\mathcal{S}^{\rm PR} = \mathcal{D}^{-\frac{1}{2}} \mathcal{F} \mathcal{D}^{-\frac{1}{2}}  - \mathbb{I},
\end{equation}
with:
\begin{equation}
\begin{cases}
     F_{m,m'} =  (\hat{\mathbf{f}}^{(m)})_{m'}, \\
	\mathcal{F}_{m,m'} = \min(F_{m,m'},F_{m',m}), \\
	\mathcal{D} = \mathrm{diag}(F_{1,1} , \ldots, F_{M,M} ).
\end{cases}
\end{equation}
 for $m,m'=1,\ldots,M$, where $\mathrm{diag}(F_{1,1} , \ldots, F_{M,M})$ denotes the diagonal matrix with entries $F_{1,1} , \ldots, F_{M,M} $.
The PageRank correction exploits indirect relationships between vertices through the resolvent of the random-walk Laplacian. The parameter $\eta$ controls the relative contribution of direct and indirect interactions and thereby modifies the similarity structure used for spectral clustering.

\section{Clustering procedure assessment}
\label{sec:performance}

\subsection{Monte Carlo experiments}

\subsubsection{Experimental setup}

The proposed procedure is applied to $N_{\rm MC} = 1000$ ($M=6$) and $N_{\rm MC} = 100$ ($M=20$) independent realizations of mfBm at sample size $N \in \{ 2^{13}, \ldots, 2^{20} \}$ with self-similarity parameters $\underline{H}=(H_1,\ldots,H_M)$ specified below.
The covariance matrix $\mathbf{\Sigma}$ has unit diagonal entries and off-diagonal entries $r=0.5$ for $M=6$ and $r=0.4$ for $M=20$.
The $M\times M$ mixing matrix $\mathbf{W}$ was drawn at random and kept fixed for all experiments (when not specified otherwise).
Wavelet analysis is performed with the least asymmetric Daubechies3 mother wavelet and the linear regressions are performed across scales ranging from $2^{j_1}=2^{3}N/N_0$ to $2^{j_2}=2^{6}N/N_0$ with $N_0=2^{13}$.
For the bootstrap procedure, we generate $R = 500$ resamples using block size $L_B = 6$. For the testing procedure, False Discovery Rate is set to $\alpha = 0.05$ (when not specified otherwise).
For PageRank regularization, the parameter $\eta$ is set to $1$ throughout the experiments.

\begin{figure}[!t]
\centering
\includegraphics[width=0.85\linewidth]{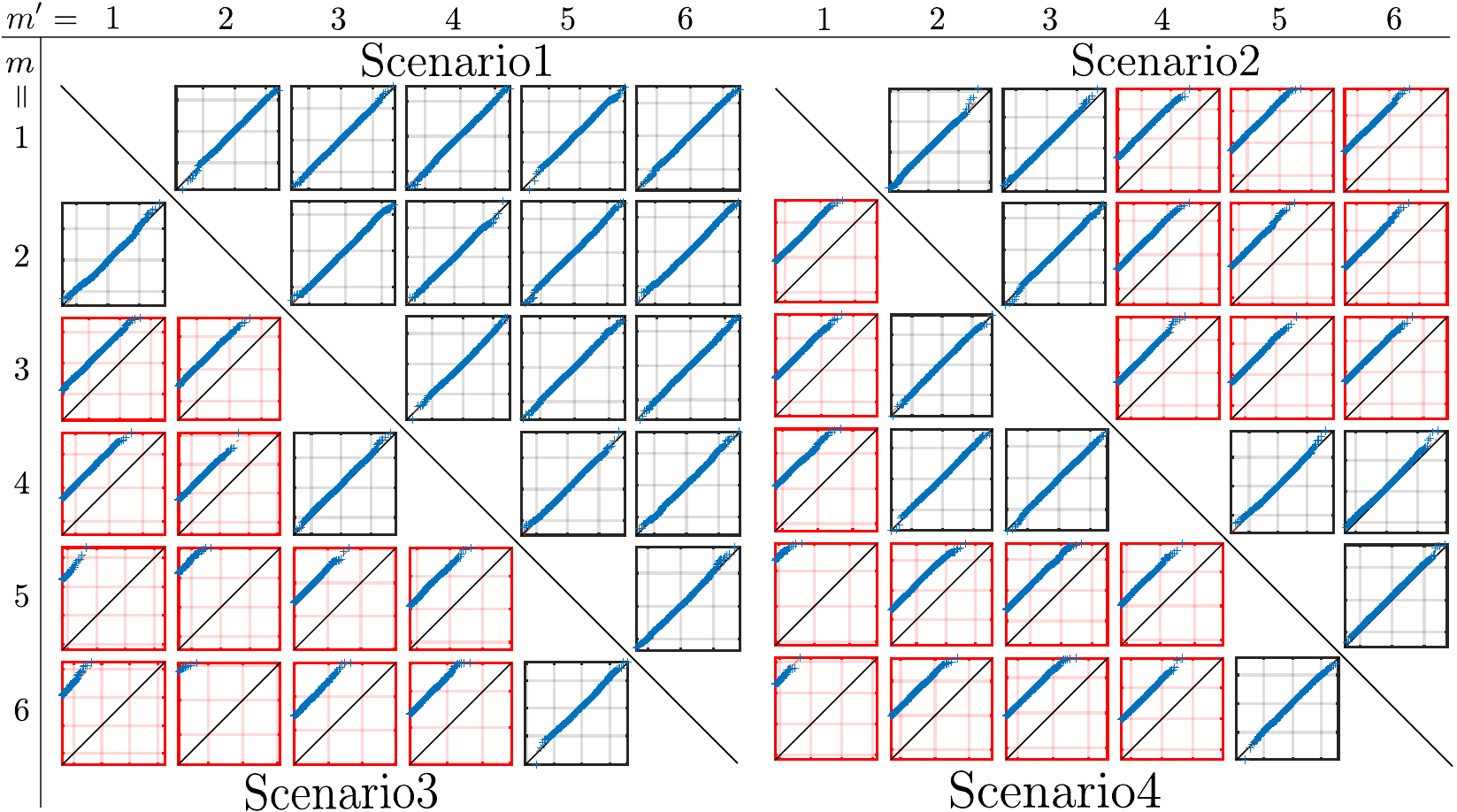}
\caption{\label{fig:qqplot_gaussstatMCH0} {\bf Distributions of the statistics $\hat \delta_{m,m'}$.} Quantile-quantile plots of $\hat\delta_{m,m'}$ across Monte Carlo realizations against centered Gaussian distributions with standard deviation $\hat\sigma_{m,m'}$ estimated by Monte Carlo for $1 \leq m < m' \leq M=6$ under different scenarios at sample size $N=2^{16}$. \textit{The red boxes indicate departures from $\mathcal{H}_0^{(m,m')}$.}}
\end{figure}

\begin{figure}[!t]
\centering
\includegraphics[width=0.85\linewidth]{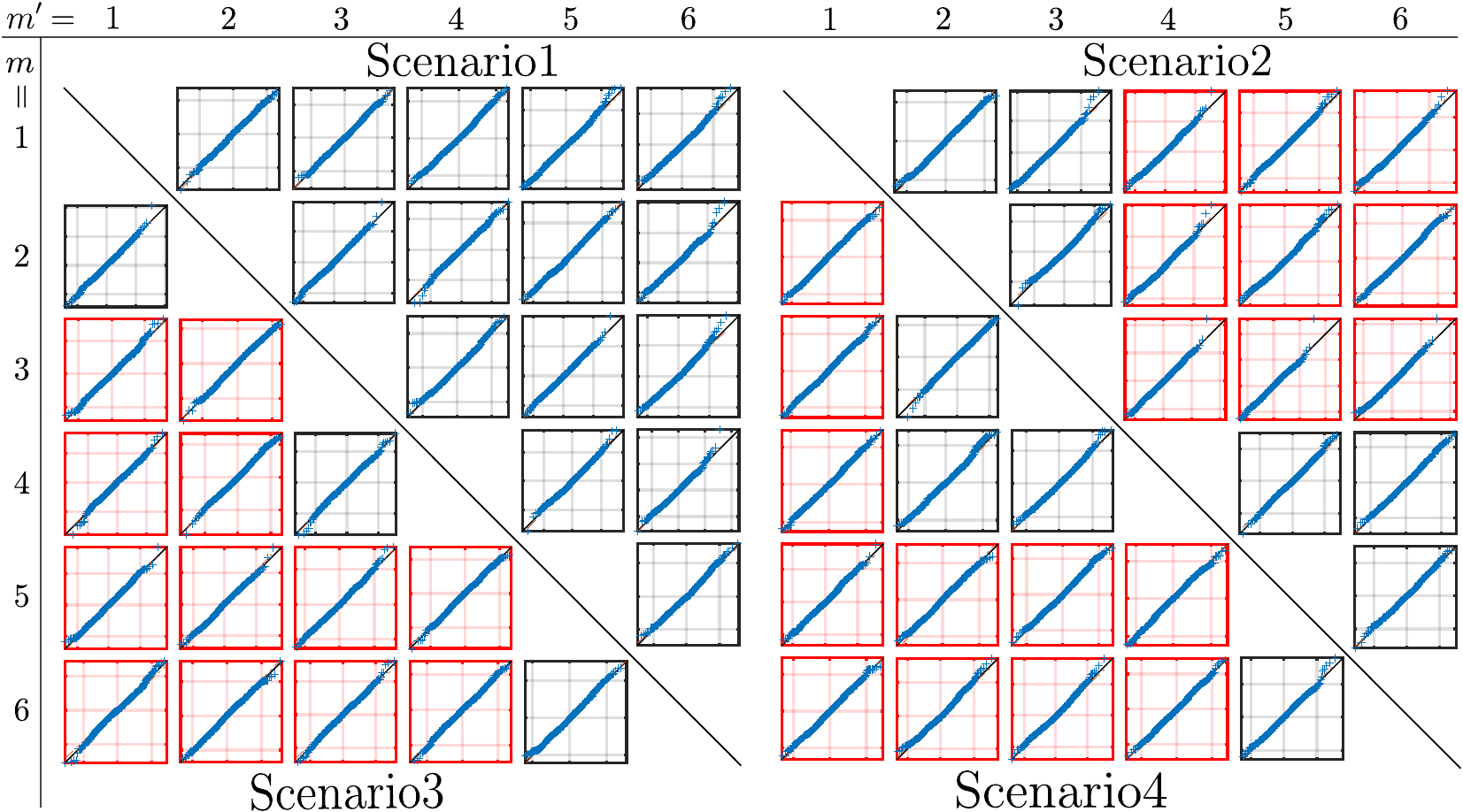}
\caption{\label{fig:qqplot_gaussstatBSH0} {\bf Distribution of the bootstrap statistics $\hat \delta^*_{m,m'}$.} Quantile-quantile plots of $ \hat \delta^*_{m,m'} $ for one Monte Carlo realization against centered Gaussian distributions with standard deviation $\hat \sigma^*_{m,m'}$ for $1 \leq m < m' \leq M=6$ and different scenarios at sample size $N=2^{16}$. \textit{The red boxes indicate departures from $\mathcal{H}_0^{(m,m')}$.}}
\end{figure}

\subsubsection{Clustering performance assessment}

Clustering performance is quantified in terms of Adjusted Rand Index (ARI) and Normalized Mutual Information (NMI)~\cite{vinh2010information}: ARI measures the agreement between the estimated and true partitions corrected for chance, whereas NMI quantifies the information shared by these partitions. Both attain their maximum value of one for identical partitions.

\noindent The following scenarios are studied:
\\--
\underline{Scenario1} ($1$ cluster): $H_1 = \ldots = H_M=0.8$ ($M=6,20$).
\\--
\underline{Scenario2} ($2$ clusters): $H_m\in (0.6,0.8)$ with cluster sizes $(M/2, M/2)$ for $M=6,20$.
\\--
\underline{Scenario3} ($3$ clusters): $H_m\in (0.4,0.6,0.8)$ with cluster sizes $(2,2,2)$ ($M=6$) and  $(7,7,6)$ ($M=20$).
\\--
\underline{Scenario4} ($3$ clusters): $H_m\in (0.4,0.6,0.8)$ with cluster sizes $(1,3,2)$ ($M=6$) and  $(13,6,1)$ ($M=20$).

\begin{figure}[!t]
\centering
\includegraphics[width=0.325\linewidth]{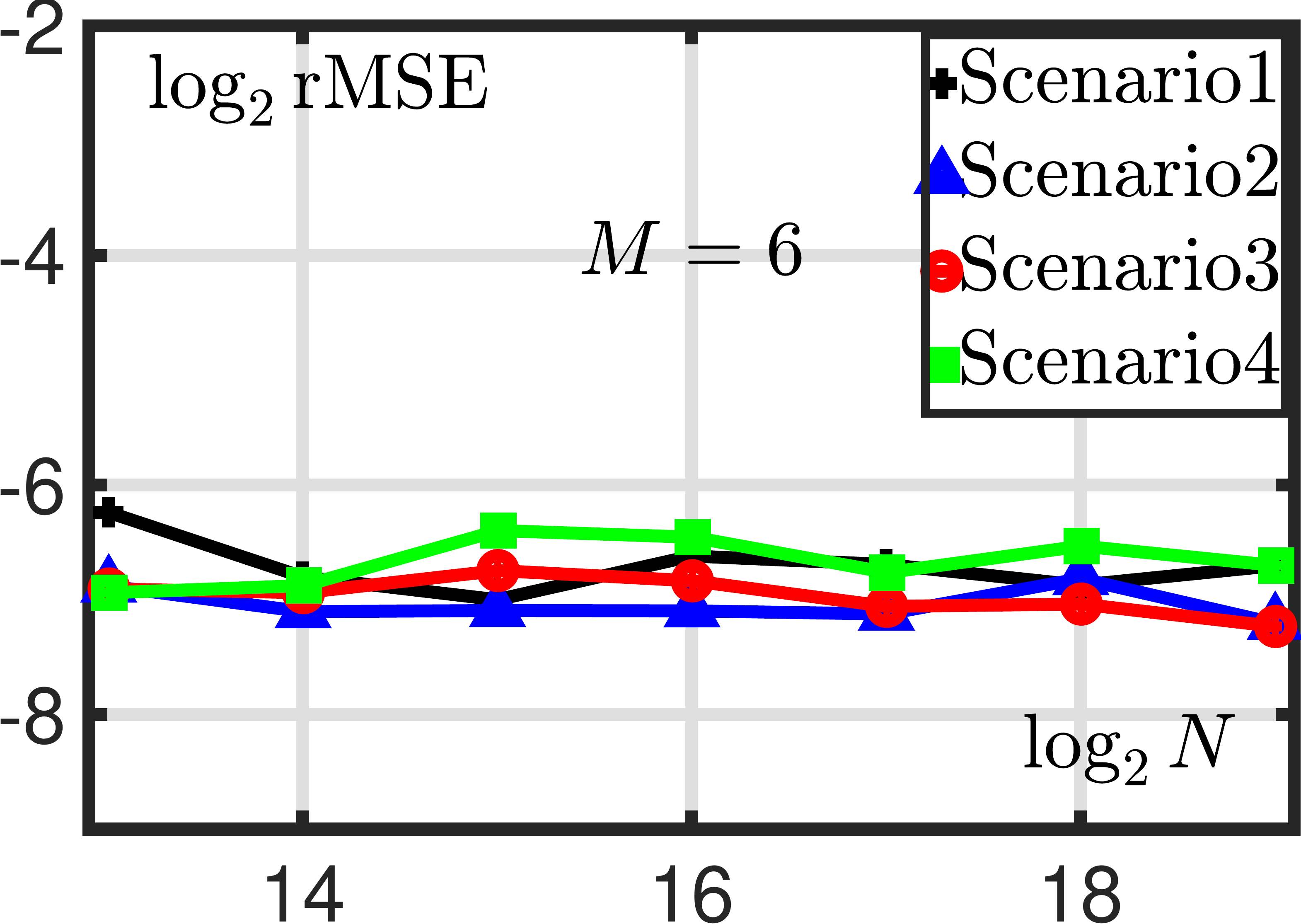}
\includegraphics[width=0.325\linewidth]{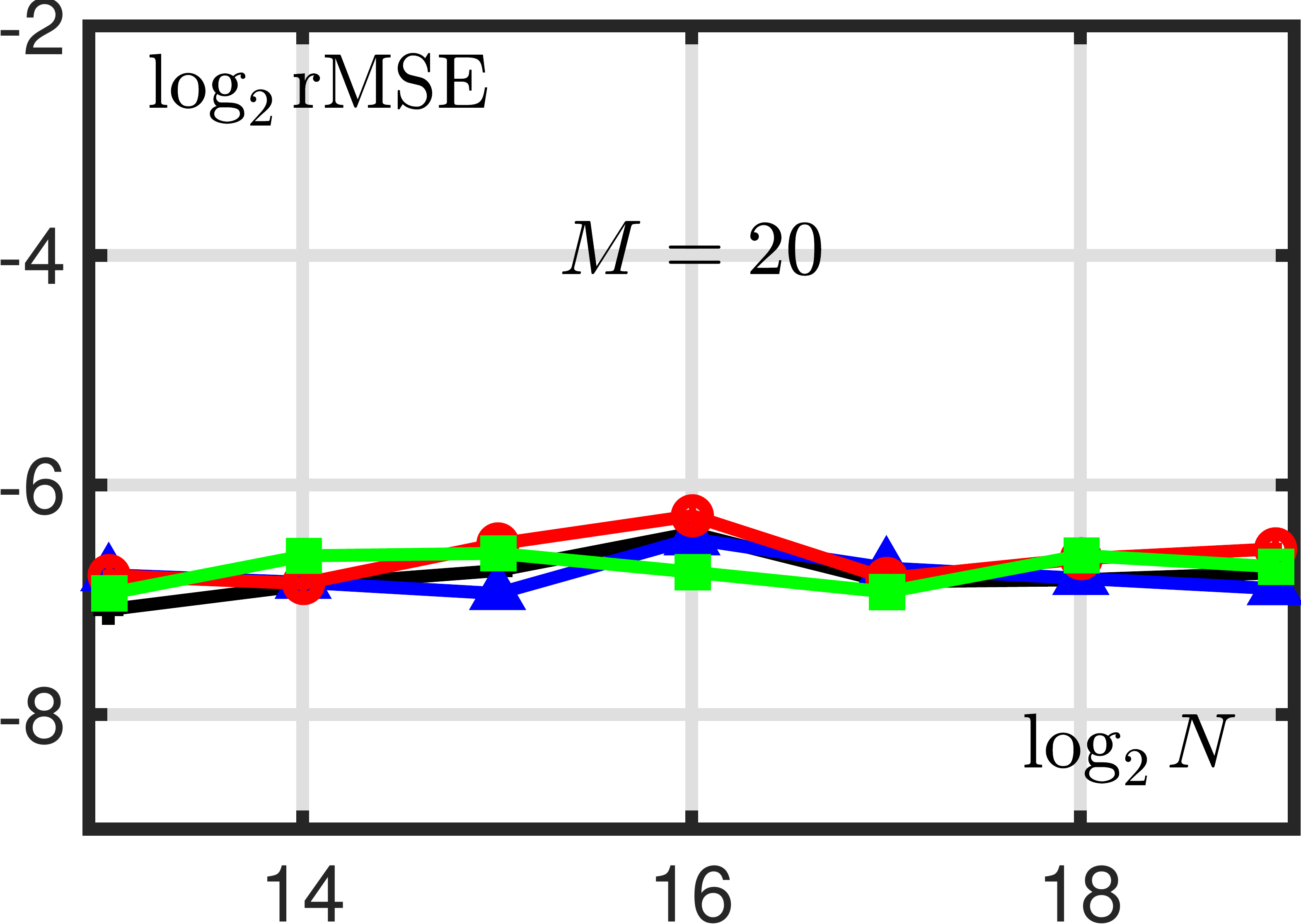}
\caption{\label{fig:BSscaleparam} {\bf Bootstrap scale parameter estimation.} Relative MSE (Monte Carlo average with $95\%$ confidence interval) of the bootstrap estimates $\hat \sigma^*_{m,m'}$ of scale parameters $\sigma_{m,m'}$ with respect to their Monte Carlo estimates $\hat \sigma_{m,m'}$ across sample sizes $N$ for different numbers of components $M$ under different scenarios.}
\end{figure}

\subsection{Bootstrap scale parameters}

The pairwise tests rely on the assumption that the statistic
$\hat\delta_{m,m'}$, $1 \leq m < m' \leq M$, is asymptotically
Gaussian, and becomes centered only under the null hypothesis
$\mathcal{H}_0^{(m,m')}$. Figure~\ref{fig:qqplot_gaussstatMCH0}
displays quantile--quantile plots of the empirical distributions of $\hat\delta_{m,m'}$ across Monte Carlo realizations against Gaussian laws with standard deviations $\hat\sigma_{m,m'}$ estimated by Monte Carlo, under several scenarios with $M=6$ components and sample size $N=2^{16}$. As expected, when $\mathcal{H}_0^{(m,m')}$ holds, the statistics $\hat\delta_{m,m'}$ are well aligned with centered Gaussian distributions, whereas under the alternative (i.e., when $\mathcal{H}_0^{(m,m')}$ is false), they follow approximately Gaussian distributions whose means deviate from zero by an amount consistent with the self-similarity gap $\lvert H_{m'} - H_m \rvert$. These observations support, in finite-sample conditions, the approximation $\mathbb{E}(\hat H_{m'} - \hat H_m) \approx H_{m'} - H_m$ for the mean of the test statistic.

The bootstrap statistic $\hat\delta^{*}_{m,m'}$, $1 \leq m < m' \leq M$, is constructed to reproduce the behaviour of the original statistic $\hat\delta_{m,m'}$ under null hypothesis $\mathcal{H}_0^{(m,m')}$. Figure~\ref{fig:qqplot_gaussstatBSH0} displays quantile--quantile plots of the empirical distributions of $\hat\delta^{*}_{m,m'}$ (for a single Monte Carlo realization) against centered Gaussian laws with standard deviations $\hat\sigma^{*}_{m,m'}$, under several scenarios with $M=6$ components and sample size $N=2^{16}$. Across all cases (whether $\mathcal{H}_0^{(m,m')}$ holds or not), the bootstrap distributions exhibit a very good agreement with their Gaussian counterparts, confirming that the bootstrap procedure accurately reproduces the distributional behaviour of the test statistic.

Finally, we assess the bootstrap estimation of the scale parameters
$\sigma_{m,m'}$ in terms of  the relative Mean Squared Error of the bootstrap estimates $\hat \sigma^*_{m,m'}$ of $\sigma_{m,m'}$ compared to the Monte Carlo estimates $\hat \sigma_{m,m'}$, defined as
$\mathrm{rMSE}
= 1/(M(M-1)/2) \sum_{1 \leq m < m' \leq M} \widehat{\mathbb{E}}\vert\hat\sigma^{*}_{m,m'}-\hat\sigma_{m,m'} \vert^2/ \vert\hat\sigma_{m,m'} \vert^2$,
where $\widehat{\mathbb{E}}$ denotes averaging over Monte Carlo realizations.

Figure~\ref{fig:BSscaleparam} reports the relative Mean Squared Error across sample sizes $N$, scenarios, and numbers of components $M$.
The results show that $\log_2 \mathrm{rMSE}$ remains below $-6$ in all configurations, i.e., a relative quadratic error on the scale parameters below $1.6\%$, with very limited variation across sample sizes $N$ and scenarios for each fixed $M$. The error level varies little with the number of components $M$, highlighting the robustness of the bootstrap estimation  procedure.

\subsection{Isolated node detection}

\begin{figure}[!t]
\centering
\includegraphics[width=0.325\linewidth]{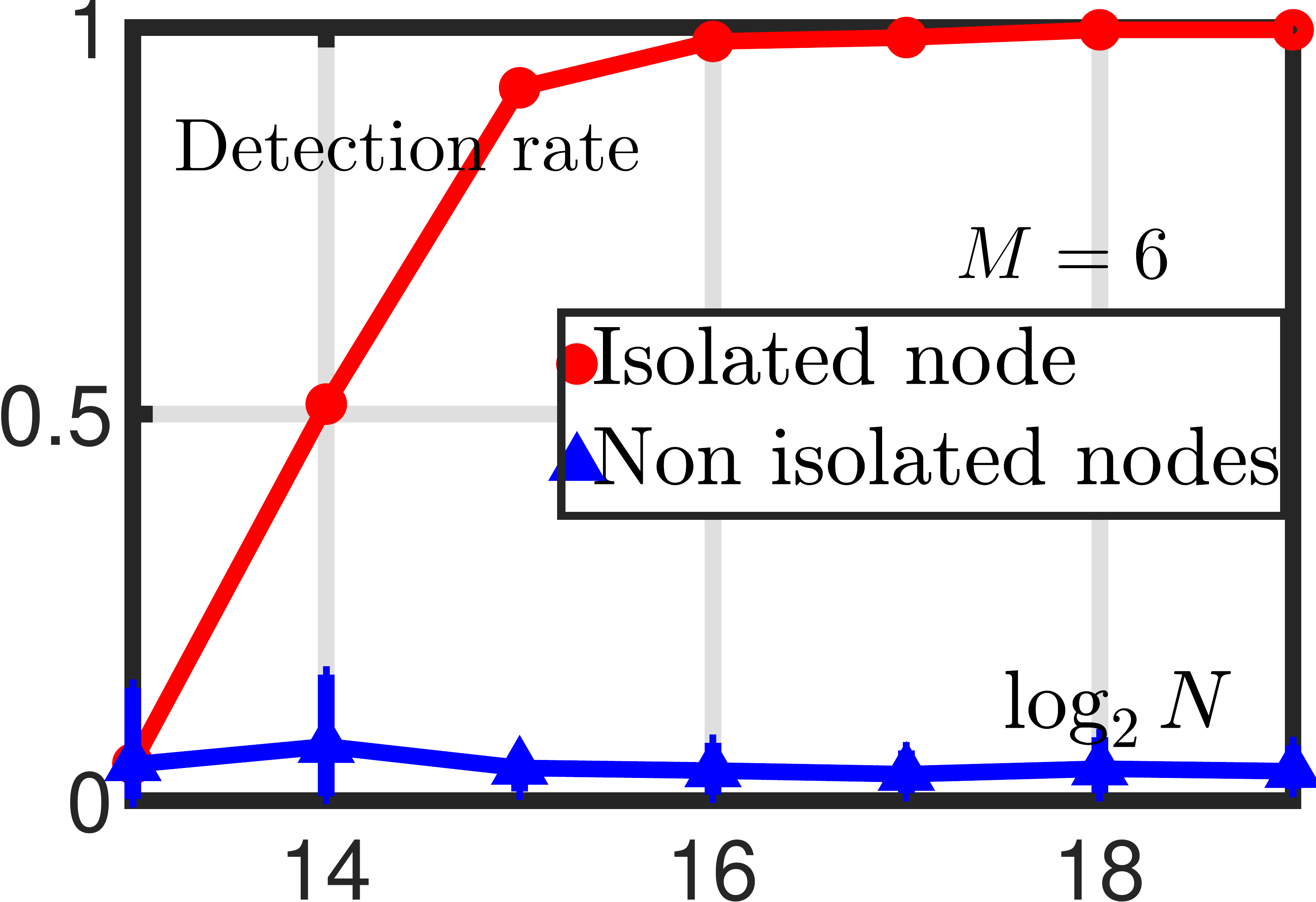}
\includegraphics[width=0.325\linewidth]{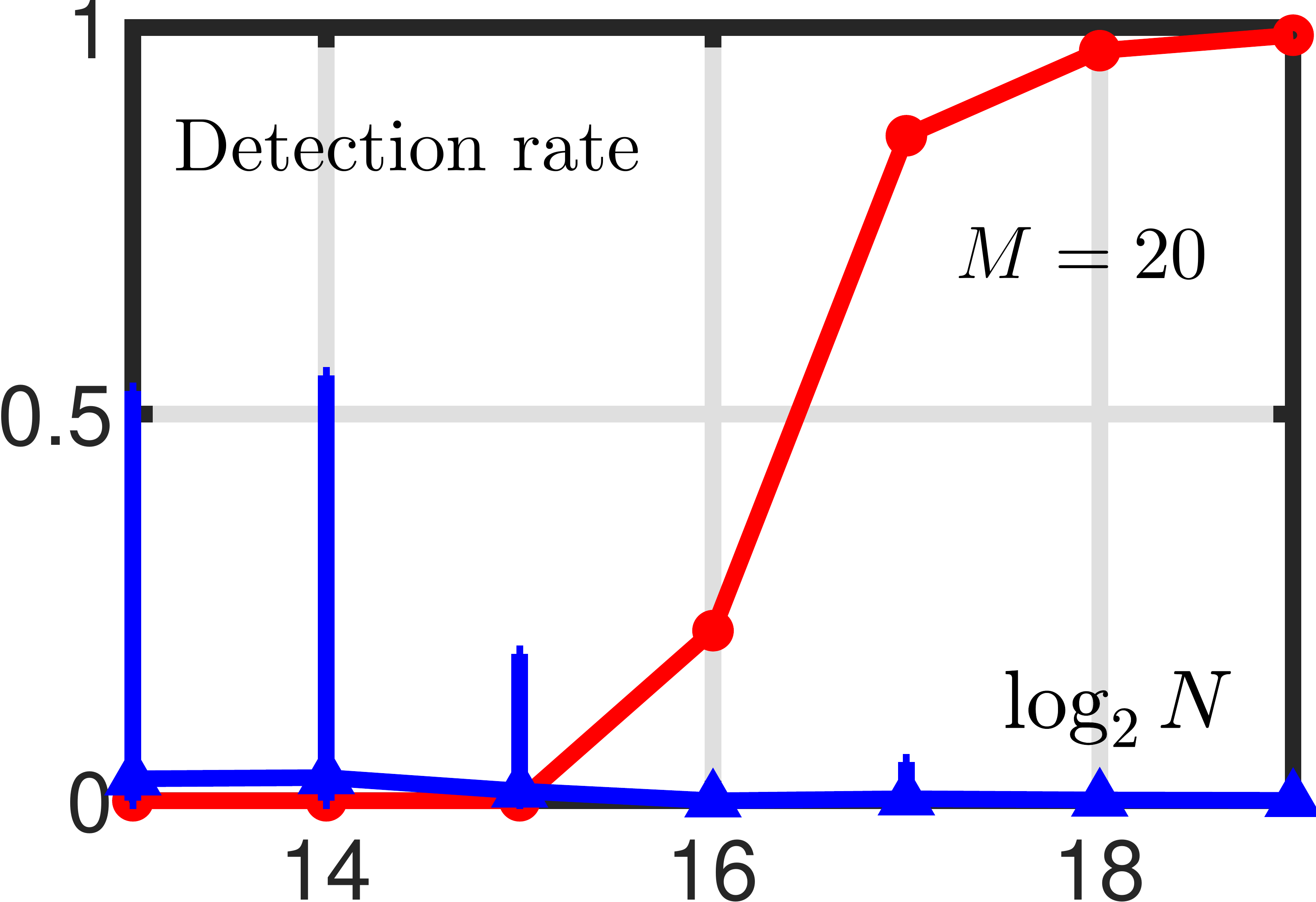}
\caption{\label{fig:detection_iso} {\bf Detection of isolated nodes.} Percentage of detected isolated nodes (Monte Carlo average $\pm$ interquartile interval) in Scenario4 with (left) $M=6$ and (right) $M=20$ components against sample sizes $N$ for (red) isolated node $H_m$ and (blue)  non-isolated nodes $H_m$ by averaging over components $m$.}
\end{figure}

Isolated nodes $H_m$ are estimated using a multiple hypothesis testing procedure for $\mathcal{H}_0^{(m)}$, $1 \leq m \leq M$. Figure~\ref{fig:detection_iso} reports the percentage of parameters $H_m$ detected as isolated for the isolated node (in red) and averaged over non-isolated nodes (in blue) across sample sizes $N$ in Scenario~4 for
both $M=6$ and $M=20$.
These results highlight the effectiveness of the proposed detection procedure for sufficiently large sample sizes $N$, while also revealing its sensitivity to the number of components $M$. In particular, isolated nodes are increasingly correctly detected as $N$ grows, though performance degrades as $M$ increases, highlighting
the need for larger sample sizes when the number of components is high. Meanwhile, the False Alarm Rate among non-isolated nodes remains close to zero across all sample sizes $N$ and both $M$.

\begin{figure}[tb]
\centering
\subfloat[$M=6$]{\includegraphics[width=0.65\linewidth]{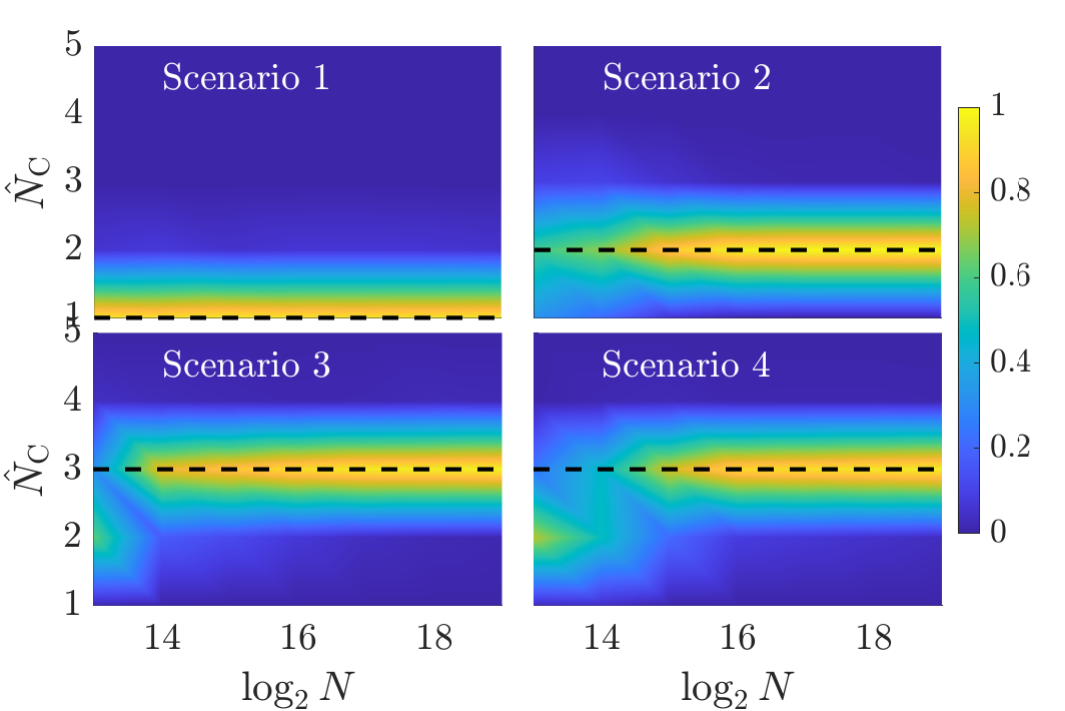}}\vspace{-4mm}\\
\subfloat[$M=20$]{\includegraphics[width=0.65\linewidth]{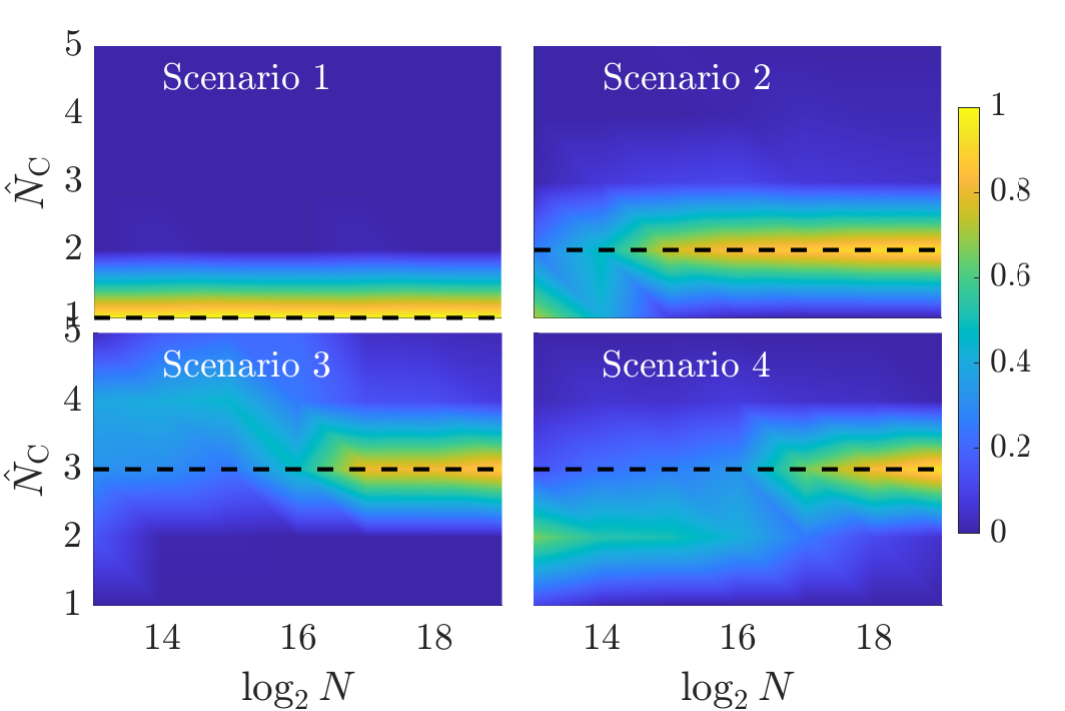}}
\caption{\label{fig:Nclusters} {\bf Estimation of the number of clusters.} Percentage of estimated numbers of clusters $\hat N_{\rm C}$ across Monte Carlo realizations for different sample sizes $N$, scenarios and numbers of components $M$. \textit{Exact number of clusters is indicated by a dashed black line.}}
\end{figure}

\subsection{Comparison of similarity matrices}

The graph can be built using the four similarity matrices
$\mathcal{S}_{m,m'}$ introduced in this work -- namely, ${\mathcal S}^{\textnormal{exp}}$, ${\mathcal S}^{\textnormal{exp, PR}}$, ${\mathcal S}^{\textnormal{pval}}$, ${\mathcal S}^{\textnormal{pval, PR}}$ --, as well as with some classical alternative similarity measures.
To be more precise, for the sake of comparison,
we consider other classical similarity matrices, namely the inverse-distance similarity
\begin{equation}
\mathcal{S}^{\rm dist}_{m,m'} =
\frac{1}{|\hat H_m-\hat H_{m'}|}\,\mathcal{I}^{(\alpha)}_{m,m'},
\end{equation}
the threshold-based similarity
\begin{equation}
\mathcal{S}^{\rm thresh}_{m,m'} =
\begin{cases}
1, & \text{if } |\hat H_m - \hat H_{m'}| < t,\\
0, & \text{otherwise},
\end{cases}
\end{equation}
and the exponential kernel
\begin{equation}
\mathcal{S}^{\rm exp-\sigma}_{m,m'} =
\exp\!\left(-\frac{|\hat H_m-\hat H_{m'}|^2}{2\sigma^2}\right)
\mathcal{I}^{(\alpha)}_{m,m'},
\end{equation}
for $1 \leq m \neq m' \leq M$, where $t$ and $\sigma$ are parameters to tune. Here, the indicator matrix $\mathcal{I}^{(\alpha)}_{m,m'}$ is applied to the non-binary similarity measures in order to incorporate the isolated node detection procedure introduced above, as in Eq.\eqref{eq:similarity_matrix}. These different methods rely on at most one parameter to tune, whereas our strategy involves $M(M-1)/2$ parameters that are automatically adjusted.

Table~\ref{tab:graphclustering_perf} reports a comparison of clustering performance obtained using the different graph constructions across various scenarios, numbers of components $M$, and sample sizes $N$. The parameters $t$ and $\sigma$ are selected within the range $[0.01,1]$ so as to maximize the ARI for each Monte Carlo replication.
The graphs constructed from our proposed similarity matrices
quasi-systematically
outperform classical alternatives for the configurations considered. The improvement stems from the fact that the proposed graph is learned from pairwise statistical inference rather than from point estimates alone. By incorporating the finite-sample precision of each estimated difference, the resulting affinities better discriminate actual similarities from estimation fluctuations, leading to more informative graph structures. Notably, these improvements are obtained even though the competing methods benefit from oracle parameter tuning based on the true cluster assignments, whereas our approach relies on quantities
learned
directly from the data.

Results further indicate that $\mathcal{S}^{\rm exp}$ slightly outperforms $\mathcal{S}^{\rm pval}$ in most settings, while both approaches yield comparable performance otherwise. In addition, the PageRank-enhanced versions $\mathcal{S}^{\rm exp, PR}$ and $\mathcal{S}^{\rm pval, PR}$ generally provide a further, modest improvement. This gain is particularly noticeable in the small-sample
regime ($N=2^{16}$) and for a large number of components ($M=20$).

In light of the results presented above, we focus on the similarity matrix $\mathcal{S}^{\rm exp, PR}$ for the remainder of the clustering and parameter estimation assessment.

\begin{table}[t!]
\caption{{\bf Comparison of similarity matrices.} Performance of the graph learning procedure in terms of NMI/ARI (Monte Carlo averages) for different scenarios, numbers of components $M$, sample sizes $N$ and similarity matrices $\mathcal{S}$.}
\centering
\setlength{\tabcolsep}{1.5mm}
\renewcommand{\arraystretch}{1.2}
\label{tab:graphclustering_perf}
\resizebox{\linewidth}{!}{\begin{tabular}{cc@{\hspace{4mm}}cccc@{\hspace{5mm}}cccc}
\toprule
\multirow{2}{*}{$N$} & \multirow{2}{*}{Similarity} & \multicolumn{4}{c@{\hspace{5mm}}}{$M=6$} & \multicolumn{4}{c}{$M=20$} \\
\cmidrule(r{5mm}){3-6}\cmidrule{7-10}
& & Scenario1 & Scenario2 & Scenario3 & Scenario4 & Scenario1 & Scenario2 & Scenario3 & Scenario4 \\
\midrule
\multirow{7}{*}{$2^{16}$} & \multirow{1}{*}{$\mathcal{S}^{\rm dist}$} & n/a / $0.56$& $0.87$ / $0.84 $& $0.90$ / $0.82 $& $0.93$ / $0.85 $& n/a / $0.33$& $0.45$ / $0.23 $& $0.59$ / $0.36 $& $0.43$ / $0.15 $\\
 & \multirow{1}{*}{$\mathcal{S}^{\rm thresh}$} & n/a / $0.75$& $0.62$ / $0.57 $& $0.58$ / $0.49 $& $0.45$ / $0.32 $& n/a / $0.90$& $0.52$ / $0.47 $& $0.73$ / $0.58 $& $0.55$ / $0.50 $\\
 & \multirow{1}{*}{$\mathcal{S}^{\rm exp-\sigma}$} & n/a / $0.72$& $0.71$ / $0.66 $& $0.69$ / $0.58 $& $0.45$ / $0.41 $& n/a / $0.91$& $0.54$ / $0.51 $& $0.70$ / $0.57 $& $0.40$ / $0.34 $\\
 & \multirow{1}{*}{$\mathcal{S}^{\rm exp}$} & n/a / $0.92$& $\textbf{0.94}$ / $0.91 $& $\textbf{0.95}$ / $\textbf{0.89} $& $\textbf{0.98}$ / $\textbf{0.94} $& n/a / $\textbf{0.99} $& $\textbf{0.57}$ / $\textbf{0.57} $& $0.79$ / $0.70 $& $0.65$ / $0.58 $\\
 & \multirow{1}{*}{$\mathcal{S}^{\rm exp, PR}$} & n/a / $\textbf{0.97} $& $0.93$ / $0.91 $& $\textbf{0.95}$ / $0.88 $& $0.97$ / $\textbf{0.94} $& n/a / $\textbf{0.99} $& $0.56$ / $\textbf{0.57} $& $\textbf{0.80}$ / $\textbf{0.73} $& $\textbf{0.71}$ / $\textbf{0.69} $\\
 & \multirow{1}{*}{$\mathcal{S}^{\rm pval}$} & n/a / $0.81$& $\textbf{0.94}$ / $0.91 $& $\textbf{0.95}$ / $\textbf{0.89} $& $\textbf{0.98}$ / $\textbf{0.94} $& n/a / $0.97$& $0.56$ / $0.54 $& $0.77$ / $0.64 $& $0.63$ / $0.52 $\\
 & \multirow{1}{*}{$\mathcal{S}^{\rm pval,PR}$} & n/a / $0.93$& $\textbf{0.94}$ / $\textbf{0.92} $& $\textbf{0.95}$ / $\textbf{0.89} $& $0.97$ / $\textbf{0.94} $& n/a / $0.98$& $\textbf{0.57}$ / $\textbf{0.57} $& $\textbf{0.80}$ / $0.71 $& $0.69$ / $0.63 $\\
\midrule
\multirow{7}{*}{$2^{17}$} & \multirow{1}{*}{$\mathcal{S}^{\rm dist}$} & n/a / $0.53$& $0.93$ / $0.91 $& $0.93$ / $0.87 $& $0.94$ / $0.88 $& n/a / $0.19$& $0.54$ / $0.34 $& $0.73$ / $0.51 $& $0.59$ / $0.30 $\\
 & \multirow{1}{*}{$\mathcal{S}^{\rm thresh}$} & n/a / $0.75$& $0.65$ / $0.60 $& $0.61$ / $0.51 $& $0.46$ / $0.33 $& n/a / $0.88$& $0.64$ / $0.63 $& $0.79$ / $0.69 $& $0.61$ / $0.57 $\\
 & \multirow{1}{*}{$\mathcal{S}^{\rm exp-\sigma}$} & n/a / $0.72$& $0.74$ / $0.70 $& $0.73$ / $0.61 $& $0.48$ / $0.43 $& n/a / $0.83$& $0.63$ / $0.61 $& $0.78$ / $0.69 $& $0.68$ / $0.61 $\\
 & \multirow{1}{*}{$\mathcal{S}^{\rm exp}$} & n/a / $0.93$& $\textbf{0.97}$ / $\textbf{0.95} $& $\textbf{0.97}$ / $\textbf{0.92} $& $\textbf{0.98}$ / $\textbf{0.96} $& n/a / $\textbf{0.99} $& $0.67$ / $0.69 $& $0.89$ / $0.87 $& $0.85$ / $0.84 $\\
 & \multirow{1}{*}{$\mathcal{S}^{\rm exp, PR}$} & n/a / $\textbf{0.98} $& $\textbf{0.97}$ / $\textbf{0.95} $& $\textbf{0.97}$ / $\textbf{0.92} $& $\textbf{0.98}$ / $0.95 $& n/a / $\textbf{0.99} $& $\textbf{0.68}$ / $\textbf{0.72} $& $\textbf{0.91}$ / $\textbf{0.89} $& $\textbf{0.86}$ / $\textbf{0.86} $\\
 & \multirow{1}{*}{$\mathcal{S}^{\rm pval}$} & n/a / $0.80$& $\textbf{0.97}$ / $\textbf{0.95} $& $\textbf{0.97}$ / $\textbf{0.92} $& $\textbf{0.98}$ / $0.95 $& n/a / $0.98$& $0.66$ / $0.66 $& $0.88$ / $0.83 $& $0.83$ / $0.81 $\\
 & \multirow{1}{*}{$\mathcal{S}^{\rm pval,PR}$} & n/a / $0.93$& $\textbf{0.97}$ / $\textbf{0.95} $& $\textbf{0.97}$ / $\textbf{0.92} $& $\textbf{0.98}$ / $0.95 $& n/a / $0.97$& $0.66$ / $0.68 $& $0.90$ / $0.87 $& $\textbf{0.86}$ / $0.85 $\\
\midrule
\multirow{7}{*}{$2^{18}$} & \multirow{1}{*}{$\mathcal{S}^{\rm dist}$} & n/a / $0.58$& $0.95$ / $0.93 $& $0.93$ / $0.88 $& $0.95$ / $0.88 $& n/a / $0.32$& $0.57$ / $0.40 $& $0.79$ / $0.59 $& $0.64$ / $0.34 $\\
 & \multirow{1}{*}{$\mathcal{S}^{\rm thresh}$} & n/a / $0.75$& $0.67$ / $0.63 $& $0.61$ / $0.54 $& $0.46$ / $0.32 $& n/a / $0.84$& $0.68$ / $0.67 $& $0.84$ / $0.77 $& $0.73$ / $0.67 $\\
 & \multirow{1}{*}{$\mathcal{S}^{\rm exp-\sigma}$} & n/a / $0.75$& $0.76$ / $0.73 $& $0.75$ / $0.63 $& $0.49$ / $0.44 $& n/a / $0.85$& $0.67$ / $0.66 $& $0.84$ / $0.76 $& $0.81$ / $0.74 $\\
 & \multirow{1}{*}{$\mathcal{S}^{\rm exp}$} & n/a / $0.93$& $\textbf{0.98}$ / $\textbf{0.97} $& $\textbf{0.97}$ / $\textbf{0.93} $& $\textbf{0.98}$ / $\textbf{0.95} $& n/a / $\textbf{0.99} $& $0.71$ / $0.74 $& $0.95$ / $0.93 $& $0.95$ / $0.94 $\\
 & \multirow{1}{*}{$\mathcal{S}^{\rm exp, PR}$} & n/a / $\textbf{0.98} $& $\textbf{0.98}$ / $0.96 $& $\textbf{0.97}$ / $\textbf{0.93} $& $\textbf{0.98}$ / $\textbf{0.95} $& n/a / $\textbf{0.99} $& $\textbf{0.72}$ / $\textbf{0.75} $& $\textbf{0.96}$ / $\textbf{0.95} $& $\textbf{0.96}$ / $\textbf{0.96} $\\
 & \multirow{1}{*}{$\mathcal{S}^{\rm pval}$} & n/a / $0.82$& $\textbf{0.98}$ / $0.96 $& $\textbf{0.97}$ / $\textbf{0.93} $& $\textbf{0.98}$ / $\textbf{0.95} $& n/a / $\textbf{0.99} $& $0.70$ / $0.72 $& $0.92$ / $0.88 $& $0.93$ / $0.91 $\\
 & \multirow{1}{*}{$\mathcal{S}^{\rm pval,PR}$} & n/a / $0.94$& $\textbf{0.98}$ / $0.96 $& $\textbf{0.97}$ / $\textbf{0.93} $& $\textbf{0.98}$ / $\textbf{0.95} $& n/a / $\textbf{0.99} $& $0.71$ / $0.74 $& $0.94$ / $0.92 $& $0.95$ / $0.95 $\\
\bottomrule
\end{tabular}}
\end{table}

\subsection{Influence of data dimension}

We thoroughly investigate the relevance of the graph learning procedure based on the similarity matrix $\mathcal{S}^{\rm exp, PR}$ by analyzing the impact of the sample size $N$, the number of components $M$ and the discrepancy $\Delta H$ between cluster values.

Figure~\ref{fig:Nclusters} reports the empirical distribution of the estimated number of clusters $\hat N_{\rm C}$ across Monte Carlo realizations as a function of the sample size $N$, for different scenarios and numbers of components $M$. In Scenario1 (one cluster), the number of clusters is almost always correctly estimated, regardless of the sample size $N$. In the other scenarios (with more than one cluster), the estimation performance improves as $N$ increases, eventually approaching $100\%$ accuracy, with a faster improvement for the smaller number of components, $M=6$.

\begin{figure}[!t]
\centering
\includegraphics[width=0.325\linewidth]{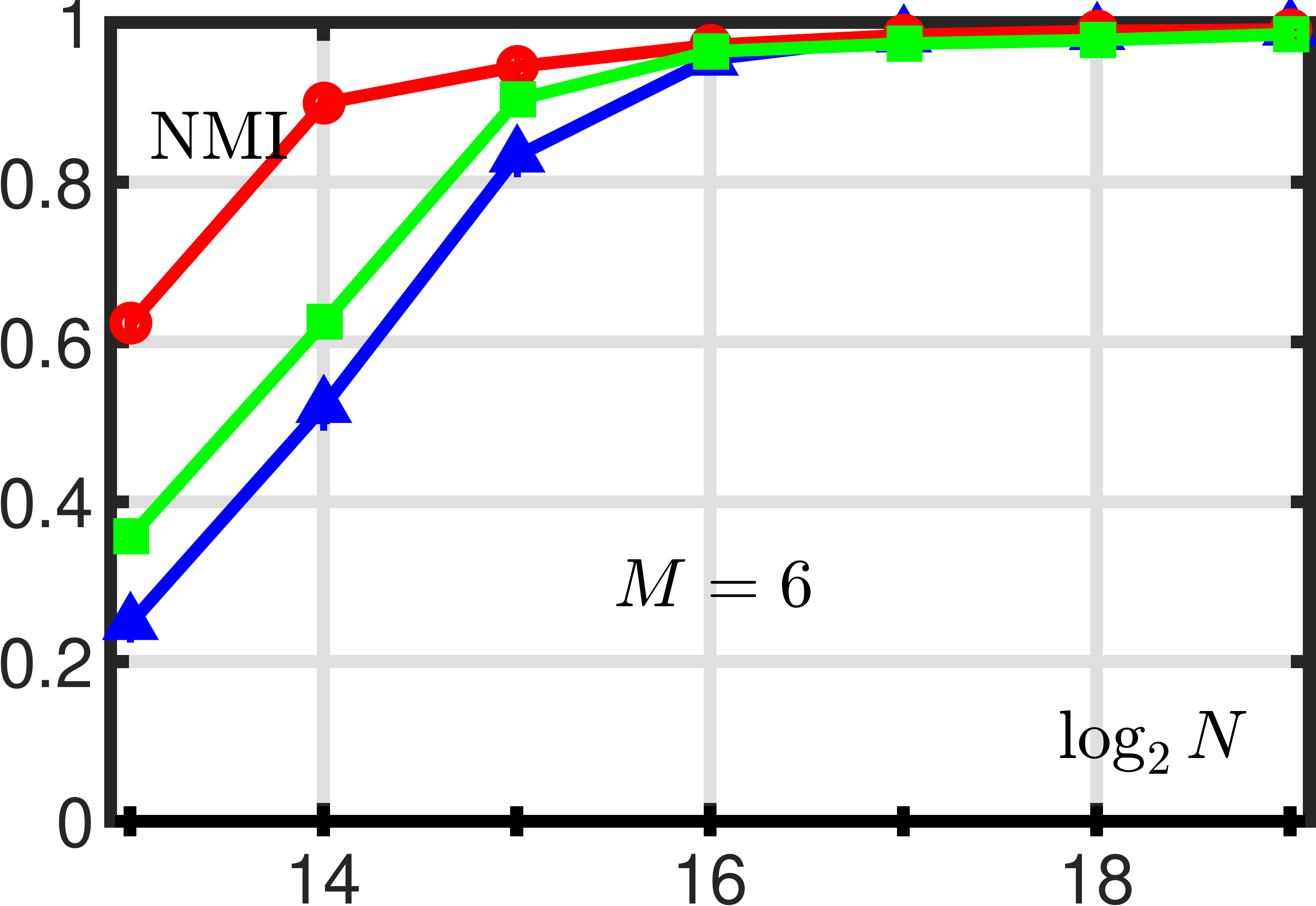}
\includegraphics[width=0.325\linewidth]{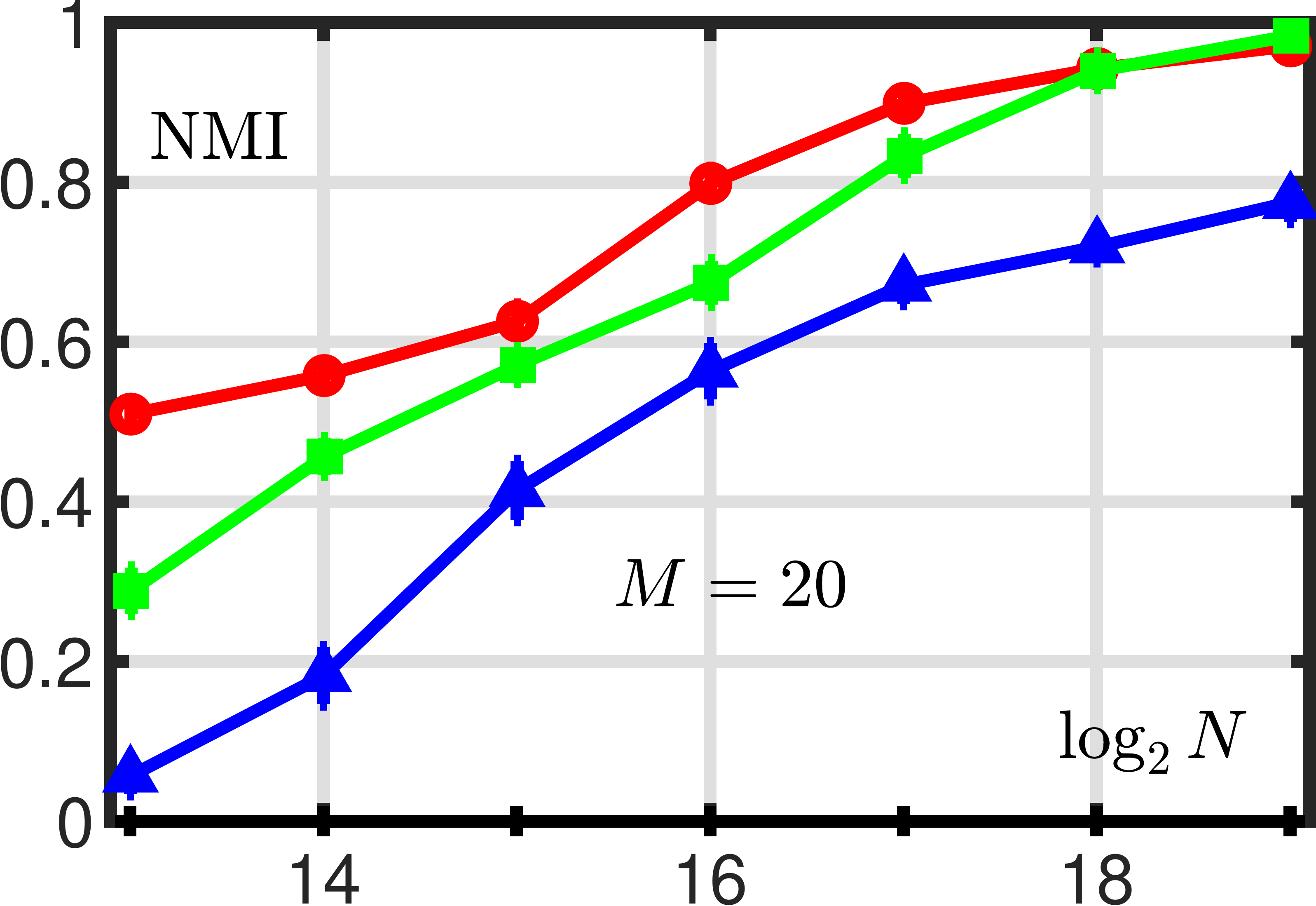}\\
\includegraphics[width=0.325\linewidth]{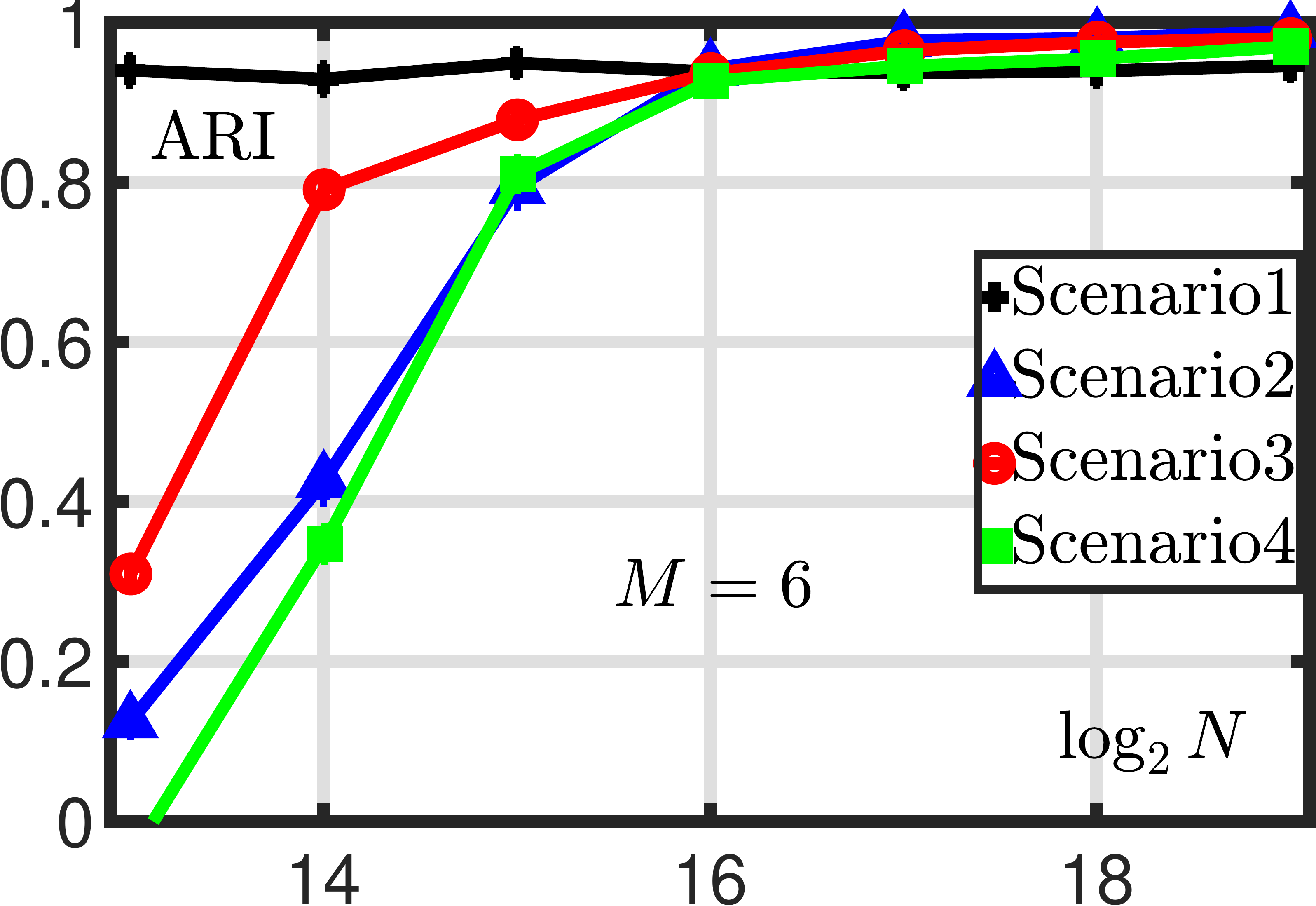}
\includegraphics[width=0.325\linewidth]{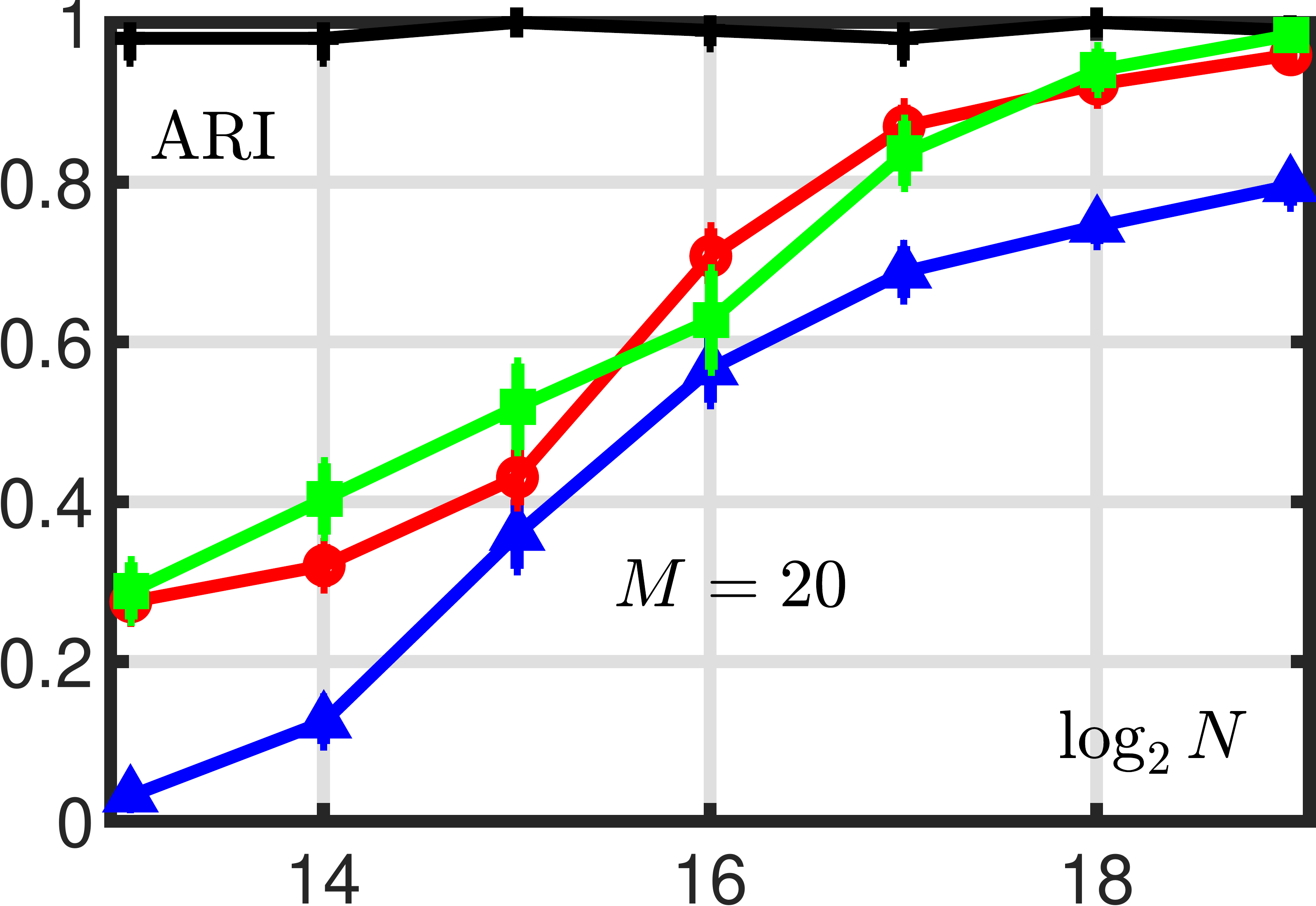}
\caption{\label{fig:asympperf} {\bf Asymptotic performance.}  (Top) NMI and (bottom) ARI across sample sizes $N$ for different scenarios with (left) $M=6$ and (right) $M=20$ components.
}
\end{figure}

Figure~\ref{fig:asympperf} reports the clustering performance in terms of NMI and ARI as a function of the sample size $N$, for different scenarios with different numbers of components $M$. In Scenario~1 (one cluster), the ARI remains close to 1 for all sample sizes $N$ and numbers of components $M$, reflecting the correct estimation of the number of clusters.
As the sample size increases, both the estimation of the number of clusters and clustering accuracy improve, approaching their oracle values in the configurations considered.
These empirical results are consistent with the expected asymptotic behaviour of the proposed inference and graph learning procedure.

\begin{figure}[!t]
\centering
\includegraphics[width=0.325\linewidth]{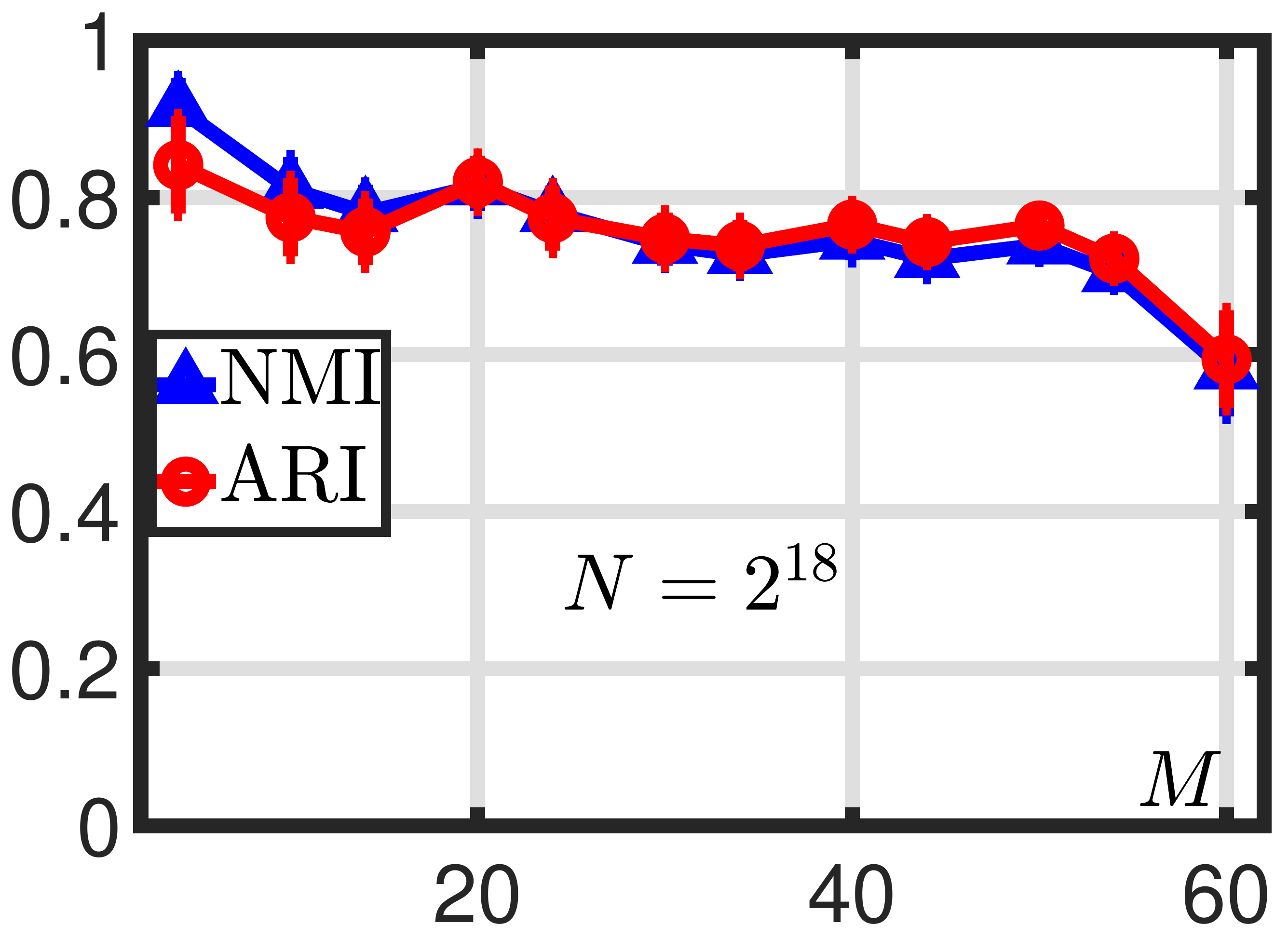}
\includegraphics[width=0.325\linewidth]{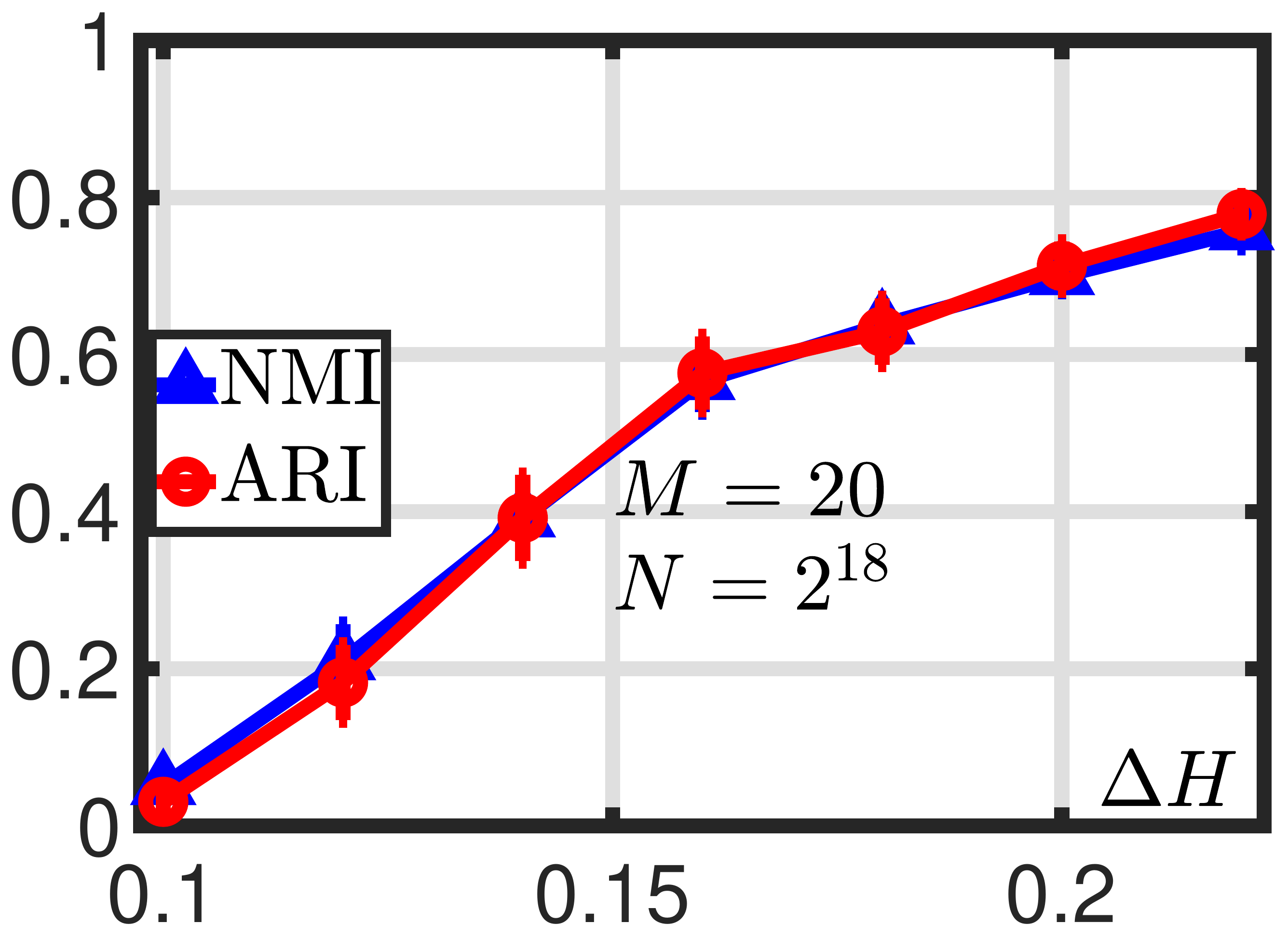}
\caption{\label{fig:pref_M_DeltaH} {\bf Impact of $M$ and $\Delta H$.}  NMI and ARI across (left) numbers of components $M$ and (right) discrepancies $\Delta H$ between scaling parameters $H_m$ of distinct clusters for $M=20$ components, under Scenario2 at sample size $N=2^{18}$.}
\end{figure}

Figure~\ref{fig:pref_M_DeltaH} reports NMI and ARI as functions of the number of components $M$ (left) and of the discrepancy $\Delta H$ (right), in a setting of two equal-size clusters at sample size $N=2^{18}$. For the study with varying $M$, we consider Scenario~2 (i.e., $\Delta H=0.2$) with a diagonal covariance matrix $\boldsymbol{\Sigma}$ and a mixing matrix $\mathbf{W}$ selected randomly for each Monte Carlo realization.
For the study with varying $\Delta H$, we fix $M=20$ components and $H_1=0.6$. We observe that (i) performance decreases slowly with $M$, highlighting its robustness to the number of components, and (ii) performance as a function of $\Delta H$ at fixed $N$ mirrors the behaviour as a function of $N$ at fixed $\Delta H$ observed in Figure~\ref{fig:asympperf}.
The latter observation is consistent with the variance of $\hat{\delta}_{m,m'}$ remaining approximately constant as $N$ grows (since the scale range $(j_1, j_2)$ is shifted upward proportionally to $N$, keeping the number of wavelet coefficients per scale fixed) while the bias decreases.

\subsection{Self-similarity parameter estimation}

We investigate whether the graph learned from $\mathcal{S}^{\rm exp,PR}$ can improve the estimation of $\underline{H}$. To this end, we define a refined estimator $\underline{\hat H}_{\rm av}$ by averaging the entries of $\underline{\hat H}$ within the detected clusters. Table~\ref{tab:graphestimation_perf} reports the root mean square error (RMSE), defined as $\sqrt{\widehat{\mathbb{E}}\Vert\underline{H}-\underline{\hat H}\Vert^2/M}$, where $\widehat{\mathbb{E}}$ denotes averaging over Monte Carlo realizations, for both estimators across different scenarios, numbers of components $M$, and sample sizes $N$. Averaging within the detected clusters substantially improves estimation in Scenario~1 (a single cluster) for all sample sizes, and increasingly improves estimation in the remaining scenarios as $N$ grows.
When clustering errors occur, pooling distinct scaling exponents may introduce additional bias, explaining the occasional deterioration observed for small sample sizes and large dimensions.
These results are consistent with the improved clustering performance observed as $N$ increases. Beyond recovering the latent cluster structure, the learned graph provides a means to improve statistical estimation by pooling information between components identified as sharing the same scaling exponent.

\begin{table}[!t]
\caption{{\bf Estimation of $\underline{H}$.} Global RMSE$\times 10^2$ of the estimates $\underline{\hat H}$ and the estimates averaged over clusters detected by spectral clustering $\underline{\hat H}_{\rm av}$ for different scenarios, numbers of components $M$ and sample sizes $N$.}
\centering
\setlength{\tabcolsep}{1mm}
\renewcommand{\arraystretch}{1.2}
\label{tab:graphestimation_perf}
\scalebox{.95}{
\begin{tabular}{cc@{\hspace{4mm}}cccc@{\hspace{5mm}}cccc}
\toprule
 \multirow{2}{*}{$N$} & $M$ & \multicolumn{4}{c@{\hspace{5mm}}}{$6$} & \multicolumn{4}{c}{$20$} \\
\cmidrule(r{5mm}){3-6}\cmidrule{7-10}
 & Scenarios & 1 & 2 & 3 & 4 & 1 & 2 & 3 & 4 \\
\midrule
\multirow{2}{*}{$2^{16}$} & $\underline{\hat H}$ & $2.95$ & $3.95$ & $\mathbf{3.87}$ & $3.41$ & $2.36$ & $\mathbf{6.41}$ & $\mathbf{5.96}$ & $\mathbf{5.41}$ \\
& $\underline{\hat H}_{\rm av}$ & $\mathbf{1.39}$ & $\mathbf{3.68}$ & $3.96$ & $\mathbf{3.08}$ & $\mathbf{0.71}$ & $6.83$ & $6.36$ & $5.89$ \\
\midrule
\multirow{2}{*}{$2^{17}$} & $\underline{\hat H}$ & $2.96$ & $3.44$ & $3.48$ & $3.15$ & $2.41$ & $5.75$ & $4.77$ & $\mathbf{4.18}$ \\
& $\underline{\hat H}_{\rm av}$ & $\mathbf{1.42}$ & $\mathbf{2.85}$ & $\mathbf{3.35}$ & $\mathbf{2.72}$ & $\mathbf{0.75}$ & $\mathbf{5.74}$ & $\mathbf{4.54}$ & $4.28$ \\
\midrule
\multirow{2}{*}{$2^{18}$} & $\underline{\hat H}$ & $2.92$ & $3.17$ & $3.30$ & $3.09$ & $2.44$ & $\mathbf{5.15}$ & $3.89$ & $3.48$ \\
& $\underline{\hat H}_{\rm av}$ & $\mathbf{1.36}$ & $\mathbf{2.40}$ & $\mathbf{3.07}$ & $\mathbf{2.63}$ & $\mathbf{0.80}$ & $5.17$ & $\mathbf{3.31}$ & $\mathbf{2.79}$ \\

\bottomrule
\end{tabular}
}
\end{table}

\section{Preictal state discrimination}
\label{sec:epilepsy}

The previous sections established that the learned graph accurately captures relationships between scaling exponents under controlled conditions. We now investigate whether this graph structure also carries discriminative information in a real multivariate biomedical application.

Self-similarity has emerged as a central tool for characterizing the temporal organization of large-scale brain activity (e.g., \cite{he2014scale,ciuciu2014interplay}), notably for the prediction of epileptic seizures~\cite{domingues2019multifractal}. While most existing analyses remain confined to univariate descriptions of scale-free dynamics, \cite{lucas2023epileptic,lucas2024multivariate} leverage the intrinsically multivariate scale invariance structure of brain signals through the estimation framework adopted here. Yet, these approaches do not explicitly account for the relationships between self-similarity parameters themselves. We investigate whether their statistical organization provides additional discriminative power for distinguishing preictal periods (immediately preceding seizure onset) from interictal periods (far away from any seizure).
The EEG recordings, acquired from pediatric patients with medically intractable epilepsy at Boston Children's Hospital, are available through the CHB--MIT Scalp EEG database~\cite{goldberger2000physiobank} (\url{https://physionet.org/content/chbmit/1.0.0/}). Signals follow the International 10--20 electrode placement system and are sampled at 256~Hz. Multivariate analysis is performed on the 19 common channels over sliding windows of 2~minutes (30720 samples). We retain the eight subjects with at least 110 interictal and 10 preictal windows. Self-similarity parameters are estimated using the least asymmetric Daubechies 2 mother wavelet over scales $2^1$ to $2^4$, corresponding to the frequency band 10--85~Hz, known to exhibit scale-free behaviour in intracranial EEG recordings~\cite{gadhoumi2015scale}.

We analyze a set of features composed of the minimum, maximum, mean and variance of the multivariate estimates $\hat H_m$, and introduce a graph feature quantifying deviations from the statistical similarity structure of the interictal state. Unlike clustering, discrimination may benefit from retaining subtle variations in pairwise similarities. We therefore consider the original pairwise p-value matrix $\mathcal{P}=(\hat p^*_{m,m'})_{m,m'}$, prior to isolated-node removal and PageRank regularization. The graph feature is defined as
\begin{equation}
\label{eq:graphfeature}
D(\mathcal{P})=\frac{2}{M(M-1)}\sum_{m<m'}\frac{(\mathcal{P}_{m,m'}-\overline{\mathcal{P}}_{m,m'})^2}{V_{m,m'}+\epsilon},
\end{equation}
where $\overline{\mathcal{P}}_{m,m'}$ and $V_{m,m'}$ denote the empirical mean and variance of the pairwise p-values across 100 randomly selected interictal reference windows, and $\epsilon=0.1\,\frac{2}{M(M-1)}\sum_{m<m'}V_{m,m'}$.
This variance-normalized distance to the average interictal similarity matrix $\overline{\mathcal{P}}$ accounts for the variability of individual statistical relationships during interictal activity.

\begin{figure}[!t]
\centering
\includegraphics[width=0.75\linewidth]{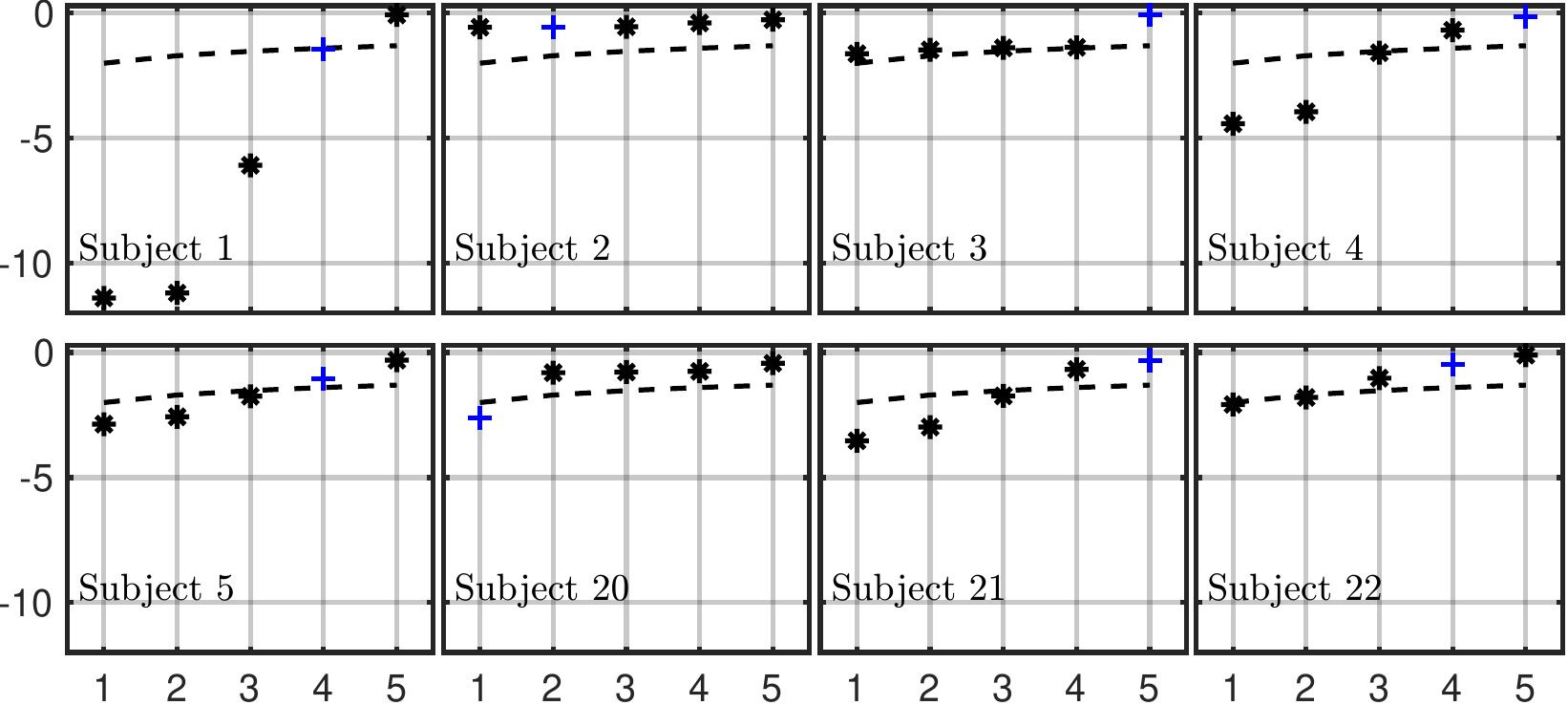}
\caption{\label{fig:epilepsy} {\bf Discriminative ability of individual features.} Sorted Wilcoxon rank-sum log-p-values $\log_{10}p_{\rm W}$ for interictal vs.\ preictal feature distributions: (black `*') four statistics of $\hat H_m$, (blue `+') graph feature $D(\mathcal{P})$, and (dashed) Benjamini--Hochberg thresholds at $\alpha=0.05$.}
\end{figure}

Figure~\ref{fig:epilepsy} displays the sorted Wilcoxon rank-sum log-p-values for the five features, evaluated on the remaining interictal windows and all preictal windows and compared against Benjamini--Hochberg thresholds at $\alpha=0.05$. The results illustrate the complementary subject-dependent discriminative information carried by the graph feature.

\begin{figure}[!t]
\centering
\includegraphics[width=0.75\linewidth]{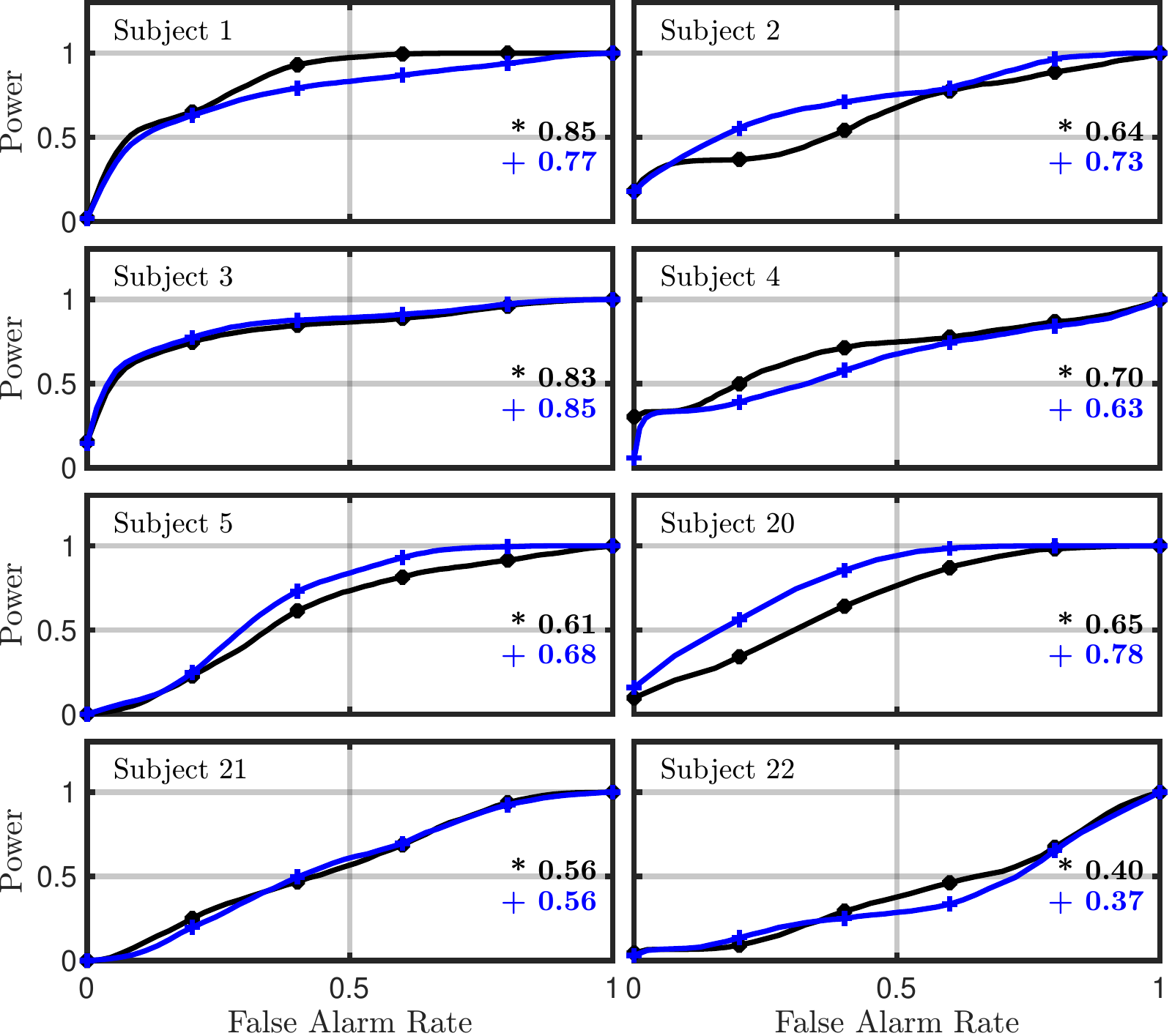}
\caption{\label{fig:epilepsyROC} {\bf Preictal state detection.} ROC curves and corresponding AUC using (black `*') the minimum, maximum, mean and variance of $\hat H_m$ and (blue `+') the minimum, mean and variance of $\hat H_m$ complemented by $D(\mathcal{P})$, averaged over 100 random selections of interictal reference windows.}
\end{figure}

Detection performance is assessed using 100 randomly selected interictal reference windows and, as test samples, all remaining interictal and all preictal windows. For each test window, feature values are converted into two-sided empirical p-values using these references.
The interictal hypothesis is rejected whenever at least one feature p-value is rejected by the Benjamini--Hochberg procedure. Varying the significance level $\alpha$ yields the receiver operating characteristic (ROC) curves.
Figure~\ref{fig:epilepsyROC} compares the ROC curves obtained using the four conventional statistics of $\hat H_m$ against those obtained by replacing the maximum with $D(\mathcal{P})$, averaged over 100 random selections of the reference windows. Both representations thus comprise four features.
\setlength{\tabcolsep}{1.5mm}
\begin{table}[!t]
\caption{\label{tab:epilepsy_perf} {\bf Detection performance.} AUC and detection power at a false alarm rate of $10\%$, averaged over subjects and repetitions.}
\centering
\begin{tabular}{lccc}
\hline
Features & Number & AUC & Power (\%) \\
\hline
$\hat H$: min, max, mean, var & 4 & 0.654 & 29.30 \\
$\hat H$: min, mean, var & 3 & 0.658 & 30.31 \\
$\hat H$: min, mean, var $+$ graph & 4 & {\bf 0.672} & {\bf 31.19} \\
\hline
\end{tabular}
\end{table}
Table~\ref{tab:epilepsy_perf} shows that incorporating the graph feature improves average AUC and detection power over the original four-feature representation. While improvements are subject-dependent, these results illustrate that the statistical relationships between scaling exponents provide complementary discriminative information at fixed feature dimensionality. Note that the present window-level analysis assesses physiological state discrimination rather than prediction performance on independent seizure episodes.

\section{Conclusion}

The present work develops a strategy for learning the statistical relationships between scaling exponents from a single observation of multivariate time series. Combining a multivariate eigen-wavelet estimator with a wavelet-domain block-bootstrap procedure, the proposed approach constructs similarity graphs that account for the estimation uncertainty of individual pairwise differences, rather than relying only on distances between parameter estimates.
Numerical experiments on multivariate fractional Brownian motion demonstrate the relevance of the proposed statistical similarity measures for recovering the latent organization of scaling exponents, with significant improvements over conventional similarity constructions. The graph-based representation also enables the estimation of the number of distinct scaling exponents and the improvement of their estimation through pooling within detected clusters.
An application to multichannel EEG recordings illustrates that the statistical similarity structure also carries discriminative information complementary to that conveyed by conventional self-similarity estimates. Beyond clustering, the proposed methodology thus provides a richer representation of multivariate scale-free dynamics that can be exploited for statistical estimation and discrimination.

\section{Acknowledgment}

\noindent Supported by ANR-18-CE45-0007 MUTATION. G.D. was partially supported by the award NSF DMS 2515732.

\bibliographystyle{plainnat}
\bibliography{references}

 \end{document}